%% file: PRIMA_REBUTTAL.tex
\documentclass{article} 
\usepackage{iclr2027_conference,times}

\input{math_commands.tex}

\usepackage{hyperref}
\usepackage{url}
\usepackage{enumitem}
\usepackage{booktabs}
\usepackage{multirow}
\usepackage{graphicx}
\usepackage[font=small,labelfont=bf,skip=4pt]{caption}

\title{State-space, attention or hybrid? \\
PRIMA: a family of foundation models for protein-protein interactions}

\author{Arturo Fiorellini-Bernardis\thanks{Corresponding author.}, Sebastien Boyer \& Oliver Bent \\
InstaDeep Ltd \\
Paris, France \\
\texttt{a.fiorellini@instadeep.com}
}

\iclrfinalcopy 
\begin{document}

\maketitle

\begin{abstract}
Protein–protein interactions (PPIs) govern essential biological processes, yet the vast majority of protein language models (PLMs) are transformers trained on single sequences. Our goal is to encode the semantics of the interaction: we ask which architectures are best suited to model PPIs, whether the sequence mixer matters, and at what scale it begins to. We present PRIMA, a family of PPI foundation models that share one training recipe and differ only in their sequence mixer: bidirectional state-space layers (PRIMA-M), full FlashAttention (PRIMA-A), and a hybrid that interleaves one attention layer every $k$ state-space layers (PRIMA-H). Each is trained at 8M and 150M parameters in two phases, pre-training on single sequences and post-training on concatenated PPI pairs; PRIMA-H is scaled up to 650M. We evaluate against the ESM2 family, LC-PLM 740M and MINT, a PPI specialist at 813M parameters, and we rebuild SKEMPI into SKEMPI-R to expose homology leakage and models that resort to recall.  At 8M the benchmarks barely separate the mixers. At 150M they separate, and PRIMA-H matches or outperforms models several times larger. On SKEMPI-R it reaches Pearson $0.451$, level with LC-PLM ($0.453$) and ahead of ESM2 650M ($0.382$) and MINT ($0.401$), with a partition-to-partition spread $4.6\times$ tighter than LC-PLM's. On Gold Standard PPI, the classification benchmark built to remove protein-identity shortcuts, it matches MINT and PRIMA-M and is ahead of LC-PLM and ESM2, surpassed only by PRIMA-H 650M. However, scaling PRIMA-H to 650M with the same recipe and token budget buys a better language model but yields diminishing returns as an interaction model: performance improves only on some benchmarks, and our analysis points to the extra capacity going mostly into representing each chain rather than the relationship between them. We believe a different approach is necessary. We find that PRIMA-H needs no positional encoding at all: permutation-equivariant attention layers can use the position encoded by state-space layers, previously demonstrated only for causal models. At 16{,}384 tokens PRIMA-H 150M encodes a complex in 74~ms and 0.8~GB against 10.5~s and 78~GB for MINT, and runs 65{,}536-token inputs on which MINT runs out of memory on an 80~GB GPU; below $\sim$2{,}000 tokens the state-space stacks are launch-bound and hold no speed advantage. PRIMA shows that a mixed state-space/attention stack produces specialist-level PPI representations at a fraction of the size and training budget.

\end{abstract}

\section{Introduction}
\label{sec:intro}

Protein-protein interactions (PPIs) regulate essential biological processes, from immune response and metabolic control, to signal transduction and gene regulation; thus, their study is crucial for understanding cellular mechanisms, identifying disease pathways, and guiding drug discovery \citep{GREENBLATT20246501, nada2024}. Having a deep learning system able to model PPIs efficiently is an actively researched topic \citep{molecules28135169} that presents two fundamental problems: a lack of large, well curated PPI datasets \citep{Kovtun2024}; the computational cost that comes with the size of interacting protein complexes \citep{Celik2024}. Whereas a large portion of the field leverages structure data \citep{biom15010141}, we direct our attention to protein language models (PLMs): experimentally acquired sequences are far more abundant and less noisy than structures, and by solving a masked language modeling (MLM) task on large corpora a model implicitly learns evolutionary, structural, and functional constraints \citep{protbert, esm2}. The vast majority of state-of-the-art PLMs are built on self-attention \citep{ProGen2, protbert, esm2}, whose computational cost scales quadratically with sequence length ($O(L^2)$). Given that multi-chain complexes often span thousands of amino acids, scalable foundation models for PPIs remain scarce, and the space of sequence mixers for PPI modelling is largely unexplored. The PPI specialist, MINT \citep{mint}, encodes each chain with an ESM2 650M backbone and couples them through cross-attention, and caps training at 512 tokens per chain. An initial attempt at efficient PPI modelling without self-attention is the proof-of-concept \citet{primapoc}: an $\sim$8M-parameter pure bidirectional Mamba1 model \citep{mamba}, trained on subsets of UniRef50 and STRING and compared against a size-matched encoder-only transformer.

Our goal is to find the best way of encoding the semantics of the interaction between chains in protein complexes. We test whether solving MLM on concatenated PPI sequences allows the model to learn the joint statistics of the complex and interaction-relevant patterns without experimental labels. To do so, we explore state-of-the-art architectures, we deploy them to model long input PPIs and assess how they solve the task at different scales. We introduce PRIMA, a family of PPI foundation models that share a single training recipe and differ only in their sequence mixer: PRIMA-M, a stack of bidirectional state-space layers built on Mamba2 \citep{mamba2}; PRIMA-A, a stack of full FlashAttention layers \citep{flashattention}; PRIMA-H, a hybrid stack that interleaves one attention layer every $k$ state-space layers \citep{mamba2hybrid}. We train every variant at 8M and 150M parameters, and we scale PRIMA-H, the best performing variant, up to 650M. We pre-train PRIMA with MLM on single sequences to learn general protein representations, then continue on concatenated PPI pairs for interaction-specific context, and evaluate the checkpoints of both phases.

We test PRIMA against the 813M parameter PPI specialist MINT \citep{mint}, the ESM2 family (arguably the most widely used PLM), and LC-PLM 740M \citep{lcplm}, the closest published architecture to PRIMA-M, to control whether a good single sequence PLM can solve the task and if MLM is effective on PPIs. Because of the scarcity and weakness of existing PPI benchmarks, we design SKEMPI-R, a dedicated binding affinity benchmark that exposes homology leakage and recall exploitation, and use it to evaluate all the models on SKEMPI-R; we also test on three PPI classification benchmarks that the MINT authors use.

Our contributions are:

\begin{itemize}[leftmargin=1.2em, topsep=2pt, itemsep=3pt, parsep=0pt, partopsep=0pt]
  \item \textbf{A controlled comparison of sequence mixers for multi-chain protein modelling.}
  Three mixers, identical data, recipe and parameter count, at multiple scales, evaluated before and after PPI post-training, with cost measured.
  \item \textbf{SKEMPI-R.}
  A rebuilt binding-affinity regression benchmark that exposes homology leakage and tests when the models exploit recall to solve it.
  \item \textbf{A scale-dependent answer.}
  At 8M the benchmarks barely separate the mixers: only Gold Standard PPI does. At 150M PRIMA-H leads the other mixers on every SKEMPI-R metric. At 650M PRIMA-H becomes a better language model, with diminishing returns for interaction semantics.
  \item \textbf{Specialist-level PPI representation at a fraction of the size.}
  PRIMA-H 150M is level with or ahead of much larger models (ESM2 650M, LC-PLM 740M and MINT 813M) on SKEMPI-R and Gold Standard PPI.
  \item \textbf{A sequential state-space and attention stack does not need positional encodings.}
  Permutation-equivariant attention layers use the sequentiality encoded by the state-space layers.
\end{itemize}

\section{Related work}

Few protein language models tackle protein interactions. MINT \citep{mint} is the closest to this work: at 813M parameters it encodes each chain with a pre-trained ESM2 650M backbone and couples them through cross-attention blocks, trained with MLM on a curated STRING split of physically interacting pairs (total training tokens on top of ESM2 not reported); the quadratic cost of vanilla attention forces a 512-token cap per chain during training, with longer chains randomly cropped. 
PPLM \citep{pplm} continues MLM training from ESM2 650M on 3.3M pairs, 360k from PDB complexes filtered by inter-chain C$\beta$ contacts and 3.0M from high-confidence STRING, with a modified attention that separates intra-protein attention, which uses rotary positional encodings, from inter-protein attention, which uses none, combined through a binary inter-protein mask and learnable per-layer weights; it masks 30\% of interface residues against 15\% elsewhere on the PDB pairs. 
PLM-interact \citep{plminteract} also starts from ESM2 650M and trains on concatenated pairs, but combines MLM with a supervised binary interaction loss at a 1:10 ratio and reads the interaction from a classification head, so it is a task-specific classifier rather than a general-purpose encoder. 
LC-PLM \citep{lcplm} is a stack of bidirectional Mamba1 layers, pre-trained on 1T tokens with MLM on UniRef50/90 and released at 100M, 340M, 740M and 1.3B parameters with 740M as the main model; its blocks share the input and output projections between the forward and reverse scans. A second training stage produces LC-PLM-G, which continues MLM on multi-protein sequences assembled from random walks over an interaction graph, and it reports no binding-affinity evaluation. Only the first-stage 740M checkpoint is distributed, so we evaluate that as a representation baseline and cannot evaluate LC-PLM-G. 
ProtMamba \citep{protmamba} is a 107M causal Mamba trained on 200B tokens with a fill-in-the-middle objective on sequences concatenated from the same multiple sequence alignment; it targets within-family tasks such as mutational effect prediction, not interaction between different proteins.

\section{Methods}
\label{sec:methods}

\subsection{Architecture}
\label{sec:architecture}
\begin{table}[h]
\centering
\small
\caption{The PRIMA family. All variants share the tokenizer, the tied LM head, and the block wiring; the gated-MLP ratio and depth are adjusted so the parameter counts match, since an attention mixer is lighter than a Mamba2 mixer at equal width.}
\label{tab:arch}
\begin{tabular}{llccccc}
\toprule
scale & variant & $d_{\text{model}}$ & layers & mixer layout & MLP ratio & params \\
\midrule
\multirow{3}{*}{8M}
 & PRIMA-M & 256 & 9  & 9 SSM          & 2.0 & 7.8M \\
 & PRIMA-H & 256 & 10 & 8 SSM + 2 attn & 2.0 & 8.2M \\
 & PRIMA-A & 256 & 9  & 9 attn         & 3.0 & 7.7M \\
\midrule
\multirow{3}{*}{150M}
 & PRIMA-M & 640 & 30 & 30 SSM          & 2.0 & 153.2M \\
 & PRIMA-H & 640 & 31 & 26 SSM + 5 attn & 2.0 & 153.2M \\
 & PRIMA-A & 640 & 30 & 30 attn         & 2.8 & 152.5M \\
\midrule
\multirow{1}{*}{650M}
 & PRIMA-H & 1280 & 33 & 28 SSM + 5 attn & 2.0 & 643.4M \\
\bottomrule
\end{tabular}
\end{table}

We build three mixer variants: PRIMA-M as a stack of state-space layers, PRIMA-A as a stack of self-attention layers, PRIMA-H as a hybrid stack of sequential state-space and self-attention layers. All variants are trained at 8M and 150M, PRIMA-H is also scaled to 650M. The three variants share everything except the sequence mixer: tokenizer, block wiring, tied LM head, and training recipe. To keep the parameter counts matched at each scale we adjust depth and the gated-MLP ratio, never the model width (Table~\ref{tab:arch}). An attention mixer is lighter than a Mamba2 mixer at equal width, so PRIMA-A needs a wider MLP to land at the same size.

\begin{itemize}[leftmargin=1.2em, topsep=2pt, itemsep=3pt, parsep=0pt, partopsep=0pt]
    \item \textbf{PRIMA-M}: a stack of $N$ bidirectional Mamba2 blocks, with forward and reverse scans sharing input and output projections as in \citet{lcplm}. We use bidirectional blocks because a causal model would give an asymmetric view of a complex: with the chains concatenated, no position in chain A could ever see chain B, while every position in B sees all of A. Running both directions doubles the sequence-mixing compute but leaves the $O(L)$ scaling intact.

    \item \textbf{PRIMA-A}: the same blocks with every mixer replaced by full non-causal self-attention. With no state-space layer left the model has no notion of order, so rotary positional encodings are required.

    \item \textbf{PRIMA-H}: the PRIMA-M stack with one in every $k$ blocks replaced by an attention block, $k$ chosen so that attention accounts for 15--20\% of the mixers, as in \citet{nemotronh}. The first and last blocks are always state-space, so the representation read by the LM head and by every probe comes from an SSM layer. The attention layers carry no positional encoding at all, instead provided by the state-space layers. This is common practice for causal hybrid models \citep{jamba}, but there attention can recover order from the mask alone \citep{haviv}. PRIMA-H is bidirectional, so its attention layers are permutation-equivariant and the state-space layers are their only possible source of order.
\end{itemize}

Single sequences are tokenised as \texttt{<cls>}$\,A$ during pre-training and pairs as \texttt{<cls>}$\,A\,$\texttt{<inter>}\texttt{<cls>}$\,B$ during post-training, over a 30-token vocabulary (20 standard amino acids, 5 non-standard or unknown residues, and 5 special tokens). Appendix~\ref{app:arch} gives the remaining implementation details.

\subsection{Training strategy}
\label{sec:trainingstrategy}

We pre-train on UniRef50 \citep{uniprot2023}, sampling a different UniRef90 member of each cluster at every epoch as ESM2 does: this averages 1.9 sequences per cluster. We post-train on the STRING v12 \citep{string} split curated by MINT: 96M physically interacting pairs for training and 250k held out. Inputs longer than a fixed limit are cropped to a random window, which affects about 0.001\% of the training inputs of PRIMA-H 650M and none at 8M and 150M (Appendix~\ref{app:trainingstrategy})..

Every variant is trained in two phases with the same objective: masked language modelling on 15\% of tokens, following the BERT protocol. Pre-training runs for 10 epochs on UniRef50, about 190B tokens. Post-training continues for 2 epochs on the 96M physically interacting STRING pairs curated by MINT, about 165B tokens, with all parameters unfrozen. Batches are built to a fixed token budget rather than a fixed number of sequences, so padding stays low across a wide length distribution. The learning rate follows a warm-up--stable--decay schedule. We search the peak rate separately for each model and keep the values as close as possible within a scale, so that no variant is handicapped by a schedule tuned for another. At 150M this leaves one difference: PRIMA-A trains best at $7\times10^{-4}$ against $9\times10^{-4}$ for PRIMA-M and PRIMA-H. Everything else is identical.

By the end of pre-training the 8M variants are capacity-saturated and had stopped improving since three epochs, while the 150M and 650M variants are still improving and would benefit from a longer run; we see no overfitting at either scale. Appendix~\ref{app:trainingstrategy} gives the full schedule, the batching parameters and the per-model values.

\subsection{SKEMPI-R: rebuilding the binding-affinity benchmark}
\label{sec:skempir}

The SKEMPI 2.0 \citep{jankauskaite2019skempi} set processed by MINT holds 6,706 mutants (4,947 single-point) across 343 complexes with experimentally measured $\Delta\Delta G$. The authors of MINT evaluated their model following the conventional protocol which assigns complexes to three folds at random and averages the correlation obtained on each \citep{nere}. We find four fundamental problems with it, and we address each with a fix: our goal is to build a benchmark that quantifies how well the notion of interaction is encoded in each model's representation. Appendix~\ref{app:skempir} shares a detailed analysis. 

\begin{itemize}[leftmargin=1.2em, topsep=2pt, itemsep=3pt, parsep=0pt, partopsep=0pt]
\item \textbf{The folds are drawn at random, and unseeded.} MINT's folds cannot be regenerated nor the results reproduced. Moreover, a correlation is bounded by the spread of the target it is scored against, and a test fold that happens to collect $\Delta\Delta G$ complexes with a spread much narrower than the one seen in training depresses every model that is tested on it. We find that a draw is damaged 45\% of the time. To address this, we match three totals per fold, namely the number of rows, $\sum \Delta\Delta G$ and $\sum \Delta\Delta G^2$. This aligns each fold's mean and spread to its own training set's, and we repeat the whole cross-validation over five seeded partitions. Our folds reach a spread ratio of 0.988--1.013 and a mean gap of at most 0.026~kcal/mol.

\item \textbf{Holding out complexes does not hold out proteins.} Different complexes share homologous chains: in MINT's folds, 72.9\% of test rows have a chain at least 90\% identical to one in training. A lookup table that predicts a row from the mean $\Delta\Delta G$ of the same mutation on a homologous chain of a different training complex can answer 23\% of MINT's test rows (up to 39\% of a fold), and on those rows scores Pearson 0.479, about as well as the trained models do. To address this, we split the test rows by whether the same mutation appears on a homologous chain in training, and report Pearson and Spearman correlation coefficients on both splits.

\item \textbf{Averaging per-fold correlations rewards inconsistency.} A correlation is invariant to rescaling the prediction, so scoring inside each fold hands the model a separate intercept and slope in every fold. Once a model is deployed it has only one. Measured on the same predictions and folds, averaging rather than pooling inflates every model, by 0.03 to 0.09 Pearson, and reorders them. To address this, we pool the out-of-fold predictions and score once.

\item \textbf{A correlation does not say whether a prediction is useful}, and 62\% of the $\Delta\Delta G$ variance in SKEMPI lies within complexes rather than between them, which is not what a pooled correlation measures. We report four quantities: pooled Pearson and Spearman, the mean Spearman within each complex, and the percentage by which a model's RMSE improves on a predictor that always returns the training mean.
\end{itemize}

The PPI specialists MINT and post-trained PRIMA handle multiple sequences as input naturally, the single sequence models do not. To compare them we tokenize the input as \texttt{<cls>}$\,A\,$\texttt{<cls>}$\,B$ to pre-trained PRIMA, \texttt{<cls>}$\,A\,$\texttt{<eos>}\texttt{<cls>}$\,B$\texttt{<eos>} to ESM2 and LC-PLM. We probe the frozen final-layer embeddings with ridge regression rather than an MLP, for three reasons. Ridge has a closed-form solution, so refitting returns the same answer and the spread we report comes from the folds alone. It has one scalar penalty, so it does not hand a wider model a larger probe (with roughly 4{,}500 training rows per fold against embeddings of the same dimension as the models tested, an MLP of the size MINT uses would carry more parameters than there is data to fit them). The cost is that ridge reads only what is linearly decodable. Every model reads the two sides in one input; Appendix~\ref{app:posttraining} compares this with the sides encoded apart, and PRIMA before and after post-training. Features are extracted as difference between the wild-type and mutant embeddings to align all model families (more in Appendix~\ref{app:skempir}). We also evaluate under MINT's original SKEMPI protocol as a check (see Appendix~\ref{app:skempimint}).

\subsection{PPI classification benchmarks}
\label{sec:ppiclassification}
We evaluate on three binary interaction-classification benchmarks, using MINT's splits and protocol. Gold Standard PPI \citep{bernett2024cracking} is scored as AUPRC on 52{,}048 class-balanced test pairs; Human PPI and Yeast PPI \citep{xu2022peer} as accuracy on 180 and 394 test pairs. These two test sets are so small that the choice of test pairs alone moves a model's accuracy by about $\pm0.05$ (95\% binomial interval). On Gold Standard PPI, with 52{,}048 test pairs, the corresponding interval is about $\pm0.005$. Only Gold Standard measures interaction: Human PPI and Yeast PPI are protein-disjoint re-splits of the PAN \citep{pan2010} and GUO \citep{guo2008} datasets, on which \citet{bernett2024cracking} showed that negatives are sampled such that a protein appears almost entirely in positive or almost entirely in negative pairs. Re-splitting by protein removes the overlap but not that shortcut. Appendix~\ref{app:ppiclassification} shows that a linear probe on frozen ESM2 650M embeddings with no knowledge of the interaction reaches 0.82 AUROC on Human PPI and 0.72 on Yeast PPI. On Gold Standard PPI it is instead at chance, 0.52. We therefore rank models on Gold Standard PPI, and report the other two for continuity with prior work.

The PPI specialists MINT and post-trained PRIMA handle multiple sequences as input naturally, the single sequence models do not. Every model reads both chains in one input, tokenised as for SKEMPI-R. We use MINT's probe as described in its paper, so that our numbers are comparable with it: one hidden layer of width 640, we select on the validation split, we report the mean and standard deviation over three probe-training repetitions. A disclaimer: at the time of writing, MINT's published code uses a hidden layer as wide as its input, {2},560. Appendix~\ref{app:ppiclassification} gives the full split sizes, the per-model readouts and the cropping.

\subsection{Efficiency and scaling benchmark}
\label{sec:costbench}

We measure the latency and peak memory of a single forward pass over input lengths from 128 to 65{,}536 tokens on one NVIDIA H100 80GB, at batch sizes 1 and 8. Every model runs in bf16 with the fastest kernel available to it: \texttt{mamba-ssm}'s Mamba2 for PRIMA-M and PRIMA-H, FlashAttention for PRIMA-A and PRIMA-H, PyTorch's block-wise \texttt{scaled\_dot\_product\_attention} for ESM2, and their own implementation for MINT and LC-PLM. A block-wise kernel never materialises the $L \times L$ score matrix, so ESM2's memory grows linearly with length and only its arithmetic stays quadratic; benchmarking attention against a naive implementation would overstate the comparison. MINT consumes a chain pair, so an input of length $L$ reaches it as two chains of $L/2$. Appendix~\ref{app:costbench} gives the timing protocol and further details.

\section{Results}
\label{sec:results}

\subsection{Held-out single-sequence modelling}
\label{sec:perplexityresults}

\begin{figure}[h]
    \centering
    \includegraphics[width=0.9\textwidth]{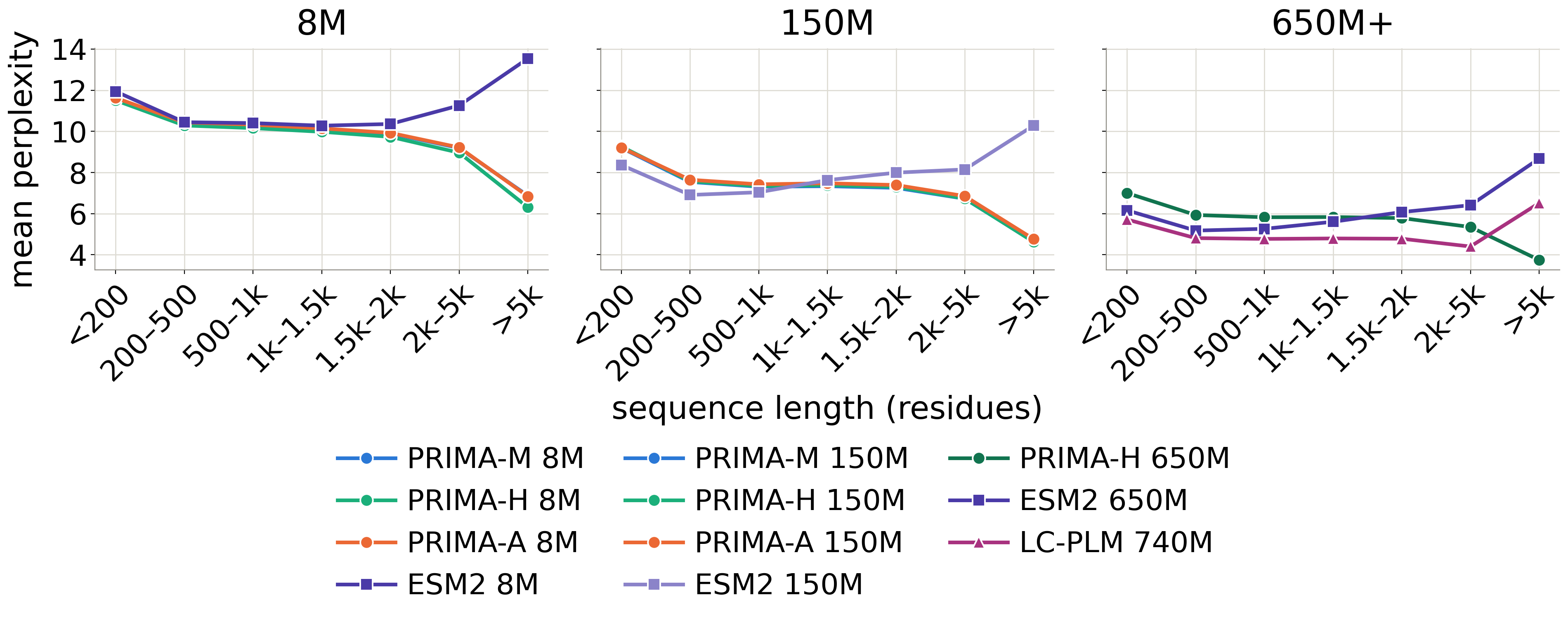}
    \caption{Mean masked-token perplexity of PRIMA, ESM2 and LC-PLM on 181{,}883 held-out single chains from STRING, binned by length; left to right: 8M, 150M, 650M - 740M. At 8M and 150M the three PRIMA lines nearly coincide. PRIMA models are tested after pre-training, $\sim$190B tokens on UniRef50, against the $\sim$1T tokens of ESM2 and LC-PLM.}
    \label{fig:ppl}
\end{figure}

After pre-training and before any PPI-specific training, we measure how well each model predicts masked residues in 181{,}883 held-out single chains drawn from STRING that do not appear in the UniRef50 corpus, with no length cap (a detailed description of the test is given in Appendix~\ref{app:perplexity}). Below 1000 residues, at 8M PRIMA is slightly ahead of ESM2, at 150M ESM2 is ahead of every PRIMA variant, consistent with the fact that PRIMA trains on $\sim$190B tokens while ESM2 on $\sim$1T. Since 82.6\% of the set is shorter than that, at 150M ESM2 is ahead on the pooled average too. From the 1000 - 1500 bin at 150M, and the 1500 - 2000 bin at 650M the ordering reverses, and from there the gap widens monotonically: above 5000 residues ESM2 150M sits at 10.28 against PRIMA-M 150M's 4.66 (Figure~\ref{fig:ppl}). The crossover is after ESM2's 1024-token training cap, and past it the two families move in opposite directions: PRIMA improves with length, as longer chains carry more context, while ESM2 degrades. This is due to the training length distribution cap, not the mixer, and PRIMA-A is the evidence: it is a pure attention stack with RoPE and it tracks the two state-space variants in every bin because it was trained without a cap. LC-PLM 740M, a bidirectional Mamba1 stack also trained on $\sim$1T tokens, is the best model in every bin up to 5000 residues, and rises only above it, to 6.51 against PRIMA-H 650M's 3.75. The three PRIMA variants stay within 0.016 nats of each other at both scales, so PRIMA-H pays nothing for carrying no positional encoding at all: as mentioned in Section~\ref{sec:architecture}, its attention layers are bidirectional and therefore permutation-equivariant, and sequence order reaches them only through the state-space layers. That this works had been demonstrated only in causal models \citep{jamba, haviv}. The three PRIMA variants differ only slightly, with PRIMA-A lagging behind, and can be considered equivalent. A detailed breakdown is given in Appendix~\ref{app:perplexity}.

\subsection{Results on SKEMPI-R}
\label{sec:skempir-results}

\begin{figure}[h]
    \centering
    \includegraphics[width=0.85\textwidth]{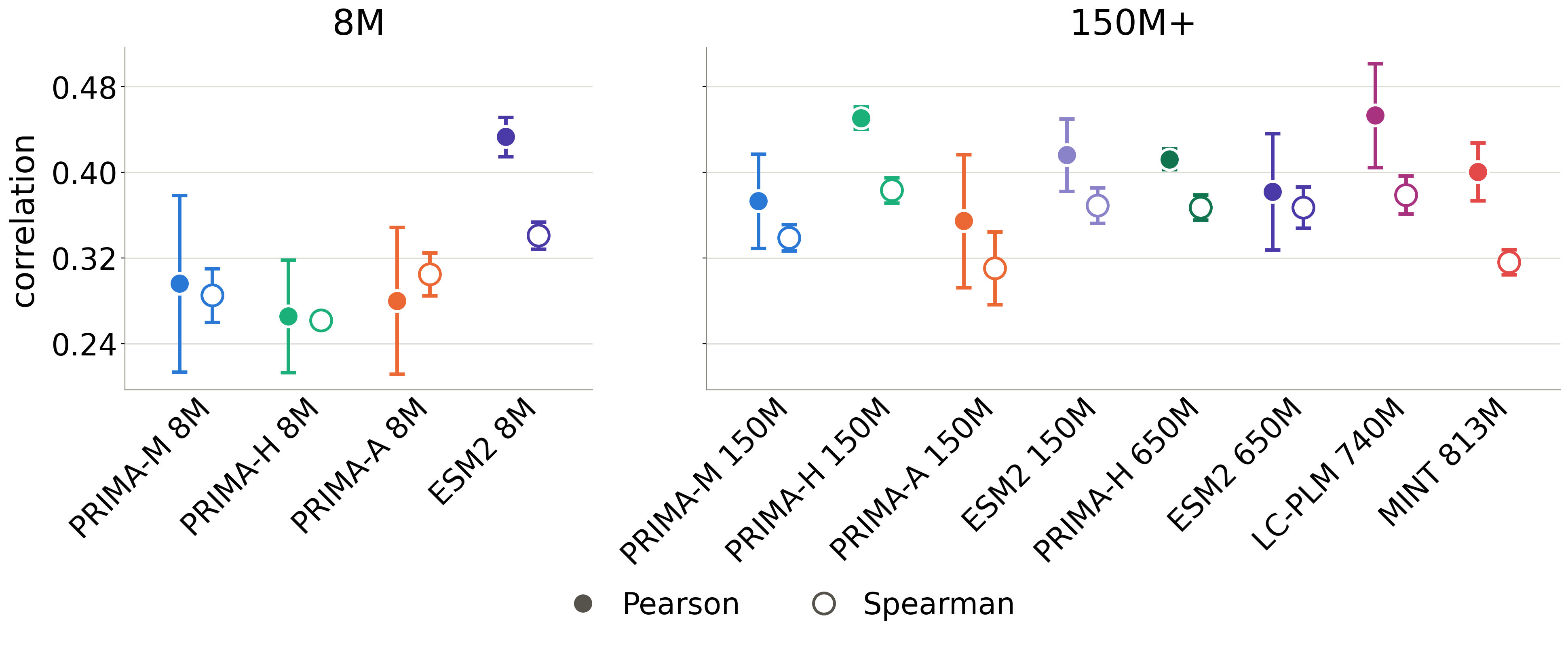}
    \caption{Performance of PRIMA, ESM2, LC-PLM 740M and MINT on pooled out-of-fold predictions on SKEMPI-R. Mean and standard deviation are calculated over the five seeded split partitions. (a) reports Pearson and Spearman correlation coefficient mean and standard deviation for PRIMA 8M and ESM2 8M; (b) reports Pearson and Spearman correlation coefficient mean and standard deviation for PRIMA 150M, PRIMA-H 650M, ESM2 150M / 650M, LC-PLM 740M and MINT.}
    \label{fig:skempir_pooled}
\end{figure}

\begin{figure}[h]
    \centering
    \includegraphics[width=0.85\textwidth]{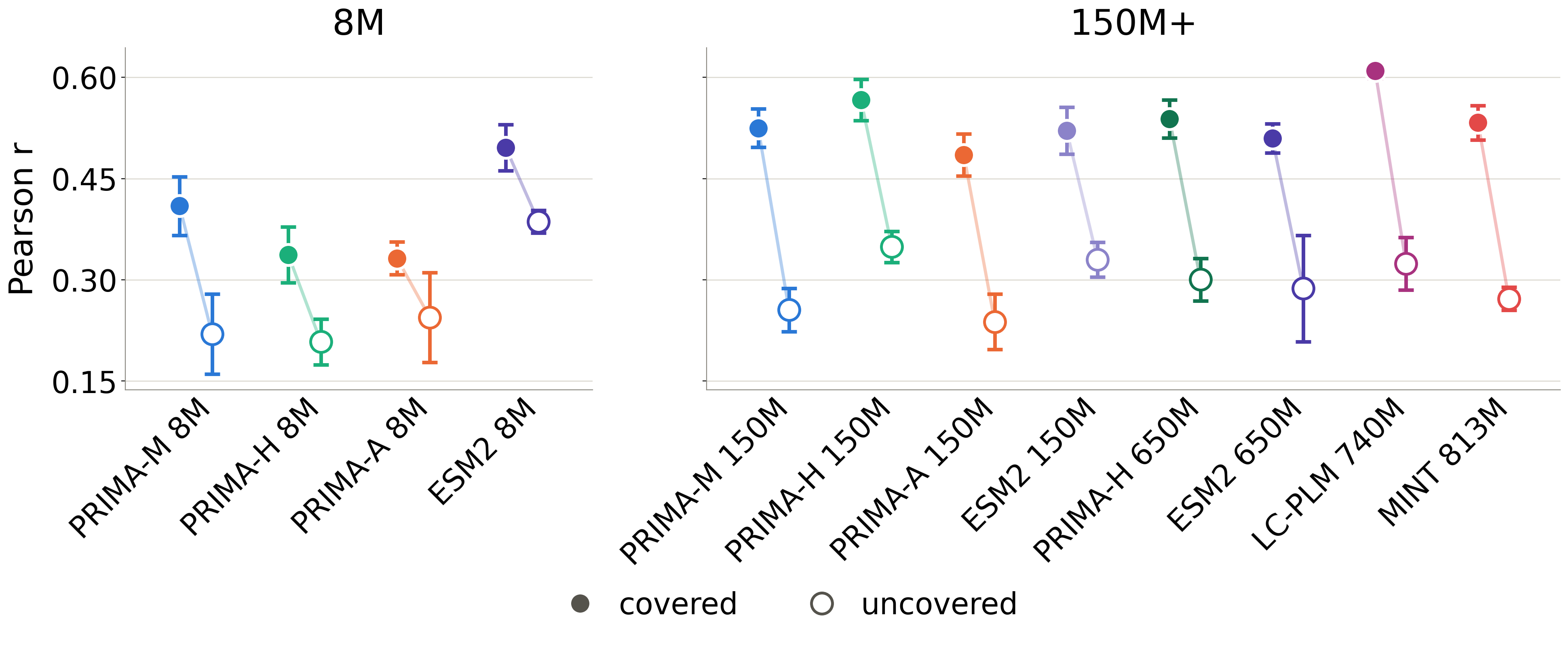}
    \caption{Pearson r of PRIMA, ESM2, LC-PLM 740M and MINT on covered (mutation seen in a homologous chain in a different complex during training) versus uncovered (mutation never seen) rows. Mean and standard deviation are calculated over the five seeded split partitions. (a) reports the correlation coefficient mean and standard deviation for PRIMA 8M and ESM2 8M; (b) reports the correlation coefficient mean and standard deviation for PRIMA 150M, PRIMA-H 650M, ESM2 150M / 650M, LC-PLM 740M and MINT.}
    \label{fig:skempir_cov_uncov}
\end{figure}

\paragraph{PRIMA-H 150M matches models five times its size.} At 150M PRIMA-H is first among the PRIMA mixers on every metric (Figure~\ref{fig:skempir_pooled} (b), Table~\ref{tab:skempir}). Probing every layer (Appendix~\ref{app:mixerlayers}) shows that PRIMA-M matches PRIMA-H at its best layer but not at the last, which every benchmark reads, and that PRIMA-M, unlike the two mixers with attention, does not use the partner to predict masked residues. PRIMA-H 150M reaches Pearson 0.451 and Spearman 0.383, level with LC-PLM 740M (0.453 and 0.379, $4.9\times$ larger) and ahead of ESM2 650M (0.382 and 0.367, $4.2\times$ larger) and MINT (0.401 and 0.316, $5.3\times$ larger). Redrawing the 343 complexes at random 1{,}000 times, with complexes that share an identical chain kept together, PRIMA-H 150M stays ahead of PRIMA-M, PRIMA-A and ESM2 650M in at least 996 of them, and ahead of MINT in 929. PRIMA-H 150M and 650M are the most stable models across partitions: PRIMA-H 150M's standard deviation is 0.011 on Pearson against 0.049 for LC-PLM and 0.054 for ESM2 650M ($4.6\times$ and $5.2\times$ smaller), and 0.41 on the margin over the null against 4.20 and 4.22 ($10\times$ smaller); PRIMA-H 650M's spread sits at 0.010 and 0.99. Since the five partitions are moment-matched by construction, a large spread means a model's score depends on which complexes it is tested on. The coverage split shows that PRIMA-H 150M and LC-PLM reach the same pooled score from different rows (Figure~\ref{fig:skempir_cov_uncov} (b)): LC-PLM leads on covered rows (0.609 against 0.566), PRIMA-H 150M has the highest Pearson on uncovered rows at 150M or more (0.349, against 0.330 for ESM2 150M and 0.324 for LC-PLM).

\paragraph{Scale yields diminishing returns.} We trained the hybrid at 650M, with the same recipe and token budget, to test whether the improvement from 8M to 150M continues. While PRIMA-H 650M is a clearly better language model (Figure~\ref{fig:ppl}), whether it performs better on SKEMPI-R is debatable: at the last layer, Pearson goes from 0.451 to 0.412, the margin over the null from 9.83\% to 7.40\% and uncovered Pearson from 0.349 to 0.300, while within-complex $\rho$ rises from 0.152 to 0.162, inside its spread of 0.017. However, probing every layer of PRIMA-H 150M and 650M (Figure~\ref{fig:layerprobe}, Appendix~\ref{app:primah650}) shows that the best embeddings for the task are not at the last layer: both peak at layer 9, where the 650M is ahead (Pearson 0.516 against 0.488, in all five partitions). The lead comes from the mutated chain, and in the middle of the stack the 650M's partner chain carries no usable signal, consistent with the extra capacity going into representing each chain rather than the relationship between them. PRIMA-H 650M also improves on Gold Standard PPI (Section~\ref{sec:ppiclass-results}). Note that the 650M model sees about $4\times$ fewer tokens per parameter than PRIMA-H 150M, so we read this as a result about this recipe and budget: Appendix~\ref{app:primah650} gives the full analysis.

\paragraph{The result does not depend on our benchmark.} A fair objection to SKEMPI-R would be that we designed it and then won on it. We therefore evaluated every 150M or larger model a second time under MINT's protocol (complex-disjoint folds drawn at random, MLP probe, average per-fold correlations). PRIMA-M and PRIMA-H 150M mean scores are still ahead of every baseline (Figure~\ref{fig:skempimlp}, Appendix~\ref{app:skempimint}), but the spread across the three folds (0.07–0.15) is as large as the largest gap between two models (0.08), which is why we do not read that protocol as a ranking and why SKEMPI-R exists. The redesign makes the margin trustworthy and tighter.

\paragraph{At 8M the PRIMA mixers do not solve the task.} No PRIMA model at 8M improves on the do-nothing predictor by more than $2.4\%$ (Table~\ref{tab:skempir}), against partition-to-partition spreads of 4.9 to 7.6 percentage points, so every one of those margins is consistent with zero. The mixers also point in different directions: PRIMA-A is first on Spearman, within-complex $\rho$ and the margin, PRIMA-M on Pearson, and PRIMA-H, first among the mixers on everything at 150M, is last on Pearson. We read this as the benchmark having no resolving power between the mixers at 8M. ESM2 8M, with both chains in one input, does improve on the null: Pearson 0.433 $\pm$ 0.018 and a margin of 9.50 $\pm$ 1.07\%, level with the best 150M models, and the highest uncovered Pearson of any model (0.386, Figure~\ref{fig:skempir_cov_uncov} (a)), although its within-complex $\rho$ (0.110) stays below theirs. Interestingly, ESM2 8M has the worst performance on all the PPI benchmarks, see Section~\ref{sec:ppiclass-results}.

\paragraph{Within-complex ranking is hardly solved.} Mean within-complex Spearman ranks the mutations within one complex, which is the question an experimentalist might ask: all models sit between 0.06 and 0.16, see Table~\ref{tab:skempir} and Figure~\ref{fig:skempir_within_complex_big} of Appendix~\ref{app:skempir}. PRIMA-H 650M is highest at 0.162, and PRIMA-H 150M (0.152) is level with LC-PLM (0.151) and right above ESM2 150M and 650M (0.148 and 0.149); at these values the within-complex ranking problem is essentially open. Since 62\% of the $\Delta\Delta G$ variance in SKEMPI is within complex, the pooled correlations that the literature reports are largely measuring the easier between-complex problem.

\begin{table}[t]
\centering
\caption{SKEMPI-R results. Values are mean $\pm$ standard deviation over five seeded partitions, with out-of-fold predictions pooled within each partition before scoring. We report Pearson, Spearman, within-complex $\rho$ (mean Spearman within a complex); percentage reduction in RMSE (kcal/mol) relative to a predictor that always returns the training mean. PRIMA models are post-trained; ESM2 and LC-PLM receive both chains in one input.}
\label{tab:skempir}
\small
\begin{tabular}{lcccc}
\toprule
model & Pearson & Spearman & within-complex Spearman & RMSE vs.\ null (\%) \\
\midrule
PRIMA-M 8M   & 0.296 $\pm$ 0.083 & 0.285 $\pm$ 0.025 & 0.059 $\pm$ 0.005 & 2.17 $\pm$ 7.56 \\
PRIMA-H 8M   & 0.265 $\pm$ 0.053 & 0.262 $\pm$ 0.005 & 0.064 $\pm$ 0.007 & 1.67 $\pm$ 5.57 \\
PRIMA-A 8M   & 0.280 $\pm$ 0.069 & 0.305 $\pm$ 0.020 & 0.097 $\pm$ 0.010 & 2.39 $\pm$ 4.87 \\
ESM2 8M      & \textbf{0.433} $\pm$ 0.018 & \textbf{0.341} $\pm$ 0.013 & \textbf{0.110} $\pm$ 0.021 & \textbf{9.50} $\pm$ 1.07 \\
\midrule
PRIMA-M 150M & 0.373 $\pm$ 0.044 & 0.339 $\pm$ 0.012 & 0.113 $\pm$ 0.024 & 5.40 $\pm$ 4.42 \\
PRIMA-H 150M & 0.451 $\pm$ 0.011 & \textbf{0.383} $\pm$ 0.012 & 0.152 $\pm$ 0.006 & 9.83 $\pm$ 0.41 \\
PRIMA-A 150M & 0.354 $\pm$ 0.062 & 0.311 $\pm$ 0.034 & 0.093 $\pm$ 0.020 & 4.65 $\pm$ 3.90 \\
ESM2 150M    & 0.416 $\pm$ 0.034 & 0.369 $\pm$ 0.017 & 0.148 $\pm$ 0.016 & 7.23 $\pm$ 3.14 \\
PRIMA-H 650M & 0.412 $\pm$ 0.010 & 0.367 $\pm$ 0.012 & \textbf{0.162} $\pm$ 0.017 & 7.40 $\pm$ 0.99 \\
ESM2 650M    & 0.382 $\pm$ 0.054 & 0.367 $\pm$ 0.019 & 0.149 $\pm$ 0.021 & 5.35 $\pm$ 4.22 \\
LC-PLM 740M  & \textbf{0.453} $\pm$ 0.049 & 0.379 $\pm$ 0.018 & 0.151 $\pm$ 0.015 & \textbf{9.93} $\pm$ 4.20 \\
MINT 813M    & 0.401 $\pm$ 0.027 & 0.316 $\pm$ 0.012 & 0.107 $\pm$ 0.019 & 7.73 $\pm$ 1.79 \\
\bottomrule
\end{tabular}
\end{table}

\subsection{Results on the PPI classification benchmarks}
\label{sec:ppiclass-results}

\begin{figure}[h]
    \centering
    \includegraphics[width=1\textwidth]{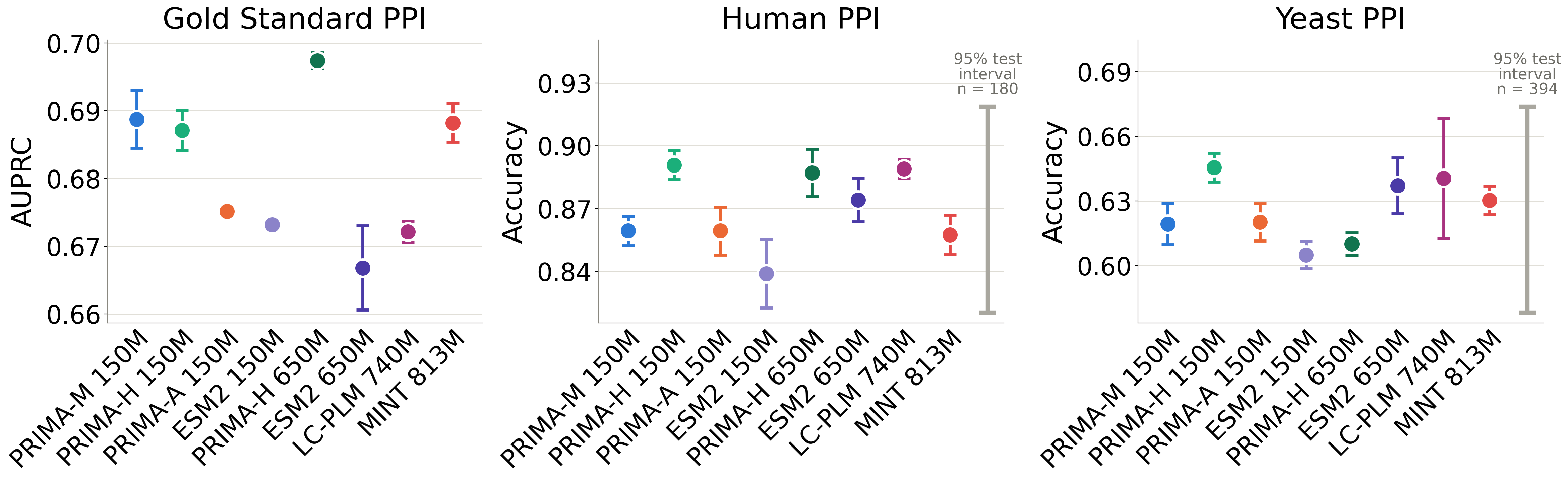}
    \caption{Results of PRIMA 150M, PRIMA-H 650M, ESM2 150M, ESM2 650M, LC-PLM 740M and MINT on Gold Standard PPI, Human PPI and Yeast PPI. Points are the mean and standard deviation over three probe-training repetitions on the same test pairs. Grey bars: the 95\% interval of one model's accuracy from the choice of test pairs; on Gold Standard PPI it is about $\pm0.005$ and not drawn (Section~\ref{sec:ppiclassification}). PRIMA is post-trained; ESM2 and LC-PLM receive both chains in one input.}
    \label{fig:ppiclassification_150M}
\end{figure}

\paragraph{At 8M only Gold Standard PPI separates the models.} PRIMA-M and PRIMA-H (0.671 and 0.670) lead PRIMA-A (0.659) and ESM2 8M (0.654), with probe standard deviations of at most 0.004 (Figure~\ref{fig:ppiclassification_8M}, Appendix~\ref{app:ppiclassification}). On Human and Yeast PPI the four models lie within 0.017 of each other, far inside the test-sample interval. ESM2 8M has the lowest scores of all models.

\paragraph{At 150M PRIMA-M, PRIMA-H and MINT lead Gold Standard PPI.} PRIMA-M 0.689, MINT 0.688 and PRIMA-H 0.687 are mutually indistinguishable (Figure~\ref{fig:ppiclassification_150M}), and all three are above PRIMA-A (0.675) and the models never trained on pairs: ESM2 150M (0.673), LC-PLM 740M (0.672) and ESM2 650M (0.667). PRIMA-A is the weakest PRIMA mixer on Gold Standard PPI at both sizes, as it is on SKEMPI-R at 150M. On Human and Yeast PPI, PRIMA-H 150M has the highest mean (0.891 and 0.646), which we report for continuity but do not rank on: its lead over every other model is smaller than the $\pm0.05$ test-sample interval (Section~\ref{sec:ppiclassification}).

\paragraph{PRIMA-H 650M is the best model on Gold Standard PPI.} It reaches 0.697, 0.010 above PRIMA-H 150M and 0.009 above MINT, whereas ESM2 does not gain from 150M to 650M (0.673 and 0.667). This is in contrast to its performance on SKEMPI-R, where the 650M scores below the 150M at the last layer on every SKEMPI-R metric except within-complex ranking (Section~\ref{sec:skempir-results}).

\subsection{Efficiency and scaling}
\label{sec:costresults}

\begin{figure}[h]
    \centering
    \includegraphics[width=0.95\textwidth]{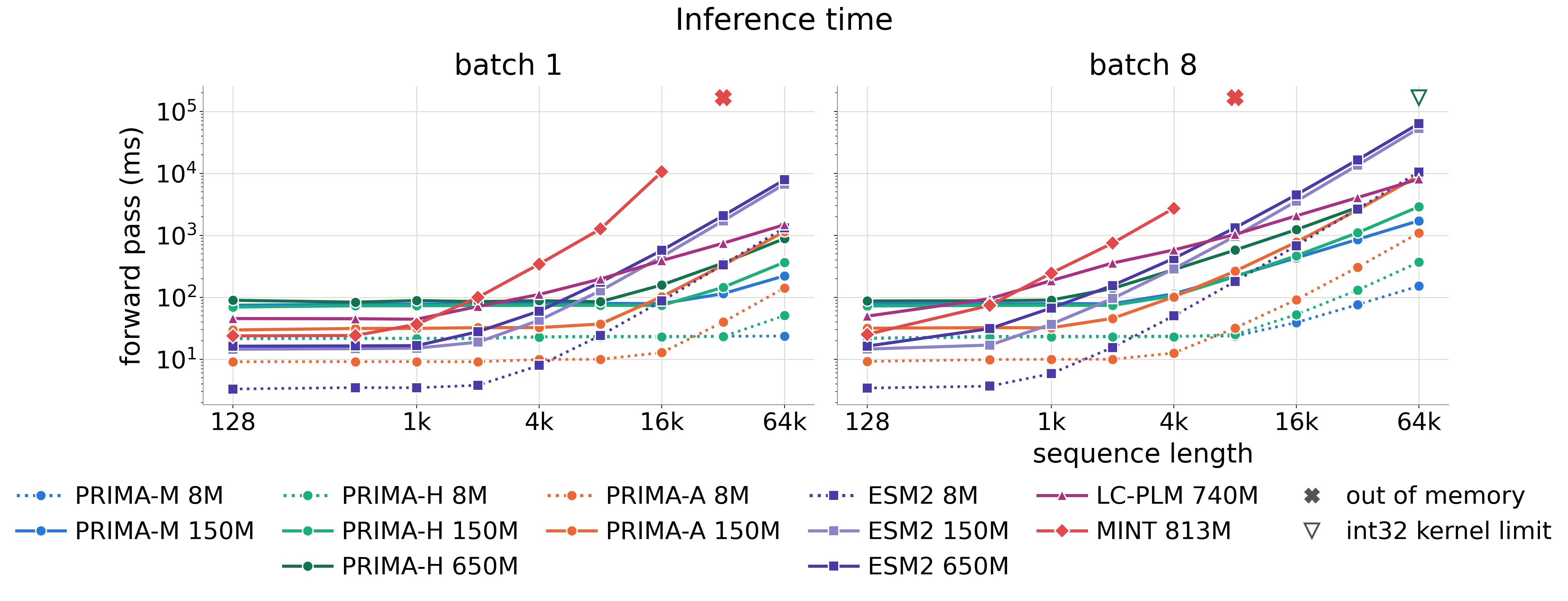}
    \caption{Time of one forward pass over the whole batch against input length, at batch sizes 1 and 8, on one H100 80GB. Dotted lines: 8M models. A cross marks the shortest input on which models run out of memory; a triangle marks PRIMA-H 650M  32-bit index limit of the mamba-ssm kernel (Appendix~\ref{app:costbench}).}
    \label{fig:inference_time}
\end{figure}

Figure~\ref{fig:inference_time} shows the forward-pass time of every model at batch sizes 1 and 8, and Table~\ref{tab:cost} in Appendix~\ref{app:costbench} gives latency and peak memory at both. The only model that ever exhausts the H100's memory is MINT: the longest input it encodes is $L=16{,}384$ at batch 1, in $10.5$~s with $78.0$~GB, against $158$~ms and $2.22$~GB for PRIMA-H 650M, the largest PRIMA model, and $73.8$~ms and $0.80$~GB for PRIMA-H 150M. LC-PLM 740M, level with PRIMA-H 150M on SKEMPI-R Pearson, takes $390$~ms and $2.55$~GB on the same input. Table~\ref{tab:costexp} in Appendix~\ref{app:costbench} gives the exponent $k$ of a fit $\text{cost} \propto (\text{tokens})^{k}$ for each model. Time grows linearly for PRIMA-M and LC-PLM ($k = 0.98$--$1.00$) and almost quadratically for ESM2 ($1.91$--$1.98$); PRIMA-A reaches $1.78$--$1.79$, short of $2.0$ because its wider gated MLP keeps the linear term relevant further out, and PRIMA-H sits in between ($1.19$--$1.40$), since 15--20\% of its blocks are attention. At equal size this is where PRIMA gains: at batch 8, PRIMA-H 150M overtakes ESM2 150M from $2{,}048$ tokens, is $2.7\times$ faster at $4{,}096$, and at $65{,}536$ takes $362$~ms per sequence against $6.7$~s, $18\times$ faster than ESM2 150M and $3.2\times$ faster than PRIMA-A 150M. PRIMA-H 650M likewise overtakes ESM2 650M from $2{,}048$ tokens, and at $32{,}768$ takes $351$~ms per sequence against $2.1$~s for ESM2 650M and $507$~ms for LC-PLM 740M. The price is paid on short inputs, where the launch time of the mamba-ssm kernels dominates: at $512$ tokens and batch 8, PRIMA-M 150M is $4.6\times$ slower than ESM2 150M. Memory grows linearly ($k = 0.88$--$0.98$) for every model except MINT, and at equal parameter count PRIMA has no advantage: PRIMA-M 150M peaks at $15.0$~GB against ESM2 150M's $14.3$~GB. MINT sits at $L^{1.63}$: it is measured as published, so its scaling and limits are a property of its implementation. Part of PRIMA-A's and PRIMA-H's margin over ESM2 150M at long inputs is a kernel effect: ESM2 150M uses head dimension 32 against their 64, and block-wise attention kernels are inefficient at the smaller value; at 650M, PRIMA-H and ESM2 both use 64.

\section{Conclusions}
\label{sec:conclusions}

We set out to ask what the best way is to represent protein-protein interactions with a language model, whether the sequence mixer matters and at what scale. We built three models that differ only in their mixer: bidirectional state-space (PRIMA-M), full attention (PRIMA-A), and a hybrid stack (PRIMA-H). We trained all of them at 8M and 150M parameters, the hybrid also at 650M, in two distinct phases with an identical recipe. We found that the mixer does matter: it matters more for PPIs than for single proteins, and that at 8M the benchmarks barely see it. At 150M, PRIMA-H is the strongest of the three mixers and matches or outperforms models several times its size. On SKEMPI-R it is level with LC-PLM 740M, ahead of ESM2 650M and MINT 813M, and, with PRIMA-H 650M, the most stable across re-draws of the split; on Gold Standard PPI, built to resist shortcuts, it is level with MINT and PRIMA-M, outperformed only by PRIMA-H 650M, the best model we tested on it. It does so with $5.3\times$ fewer parameters than MINT and a much smaller training budget. Where the PRIMA variants separate is informative: on single sequences they are within 0.016 nats of each other, at 150M they are close on SKEMPI-R after pre-training (Pearson 0.392--0.416) and separate after post-training, improving only PRIMA-H. Only the mixers with attention PRIMA-A and PRIMA-H learn to use the partner to predict masked residues, while removing the partner with the pure state-space PRIMA-M does not raise the masked-residue loss.

Cost follows the architecture as designed: PRIMA-M and PRIMA-H are slower than PRIMA-A for short inputs and small batches, where kernel launches dominate, and increasingly faster for long ones. At batch 8, PRIMA-H 650M is faster than LC-PLM 740M, a pure state-space model, at every length we ran from 512 tokens; at $32{,}768$ tokens PRIMA-H runs $12\times$ faster than ESM2 at 150M and $6\times$ faster at 650M. At batch 1, a $65{,}536$-token input fits in 2.2~GB for PRIMA-H 150M and 4.9~GB for PRIMA-H 650M, less than ESM2 650M (5.8~GB) and LC-PLM (5.6~GB). MINT is the most expensive model: for a $16{,}384$-token complex, it needs 10.5~s and 78~GB, while PRIMA-H 650M encodes it in 0.16~s and 2.2~GB. We also find that PRIMA-H does not need to carry positional encoding of any kind. Permutation-equivariant attention layers can exploit the sequentiality encoded by the state-space layers before them.

What none of these models fully solves is what an experimentalist asks: to rank mutations within individual complexes. Within-complex Spearman sits between 0.06 and 0.16 for every model tested, with PRIMA-H 650M on top and PRIMA-H 150M level with LC-PLM 740M. Since 62\% of the $\Delta\Delta G$ variance in SKEMPI is within complex, that is the part of the problem the field's pooled correlations have been least informative about.

The question of encoding the semantics of the interaction remains, at least partly, open. Scaling PRIMA-H to 650M buys a better language model but with diminishing returns as an interaction model. Solving masked language modelling on concatenated protein sequences means collapsing a complex high-dimensional embedding manifold to predict one of twenty amino acids. Since masking positions directly involved in the interface is a rare event, and residue identity is mostly determined by the local environment, MLM on PPI can be solved without knowledge of the interaction: removing the partner raises the masked-residue loss by at most 0.045 nats. Extra parameter capacity could make it easier for the model to ignore the information from partners across the interface: PRIMA-H 650M gains half as much from its partner as PRIMA-H 150M. That single-sequence models with no PPI training remain competitive on these benchmarks is consistent with this. We show that MLM encodes some knowledge of the interaction, but we believe a different training task that forces the models to exploit partner information is necessary to truly model PPIs.

\bibliography{prima_old_icml_bib}
\bibliographystyle{iclr2027_conference}

\appendix

\section{PRIMA-H 650M}
\label{app:primah650}

PRIMA-H 150M is the best mixer we tested at 150M, so we scale it and train PRIMA-H 650M. The training strategy is the same as the rest of the PRIMA family. PRIMA-H 650M keeps the family's design: $d_{\text{model}}=1280$ over 33 blocks, 28 state-space and 5 attention, a gated-MLP ratio of 2.0, and $\sim$643M parameters. The recipe is unchanged from Section~\ref{sec:trainingstrategy}, with a 25{,}000-token budget per device, GPUs $\times$ grad.\ accum. of $16$, and a peak learning rate of $6\times10^{-4}$ for pre-training and $1.5\times10^{-4}$ for post-training. We evaluate it with the protocols of Sections~\ref{sec:skempir} and \ref{sec:ppiclassification}. The results show that language modelling improves substantially, while interaction modelling improves on Gold Standard PPI and, on SKEMPI-R, mostly in the first third of the layers.

Held-out cross-entropy on the 181{,}883 single chains falls from 1.985 at 150M to 1.695, and perplexity improves in every length band (Table~\ref{tab:ppl} of Appendix~\ref{app:perplexity}). The comparison against ESM2 650M reproduces the patterns of Section~\ref{sec:perplexityresults}: ESM2 is ahead below 1500 residues, the ordering reverses from there, and beyond 5000 residues PRIMA-H is 2.3$\times$ better.

\begin{figure}[h]
    \centering
    \includegraphics[width=1\textwidth]{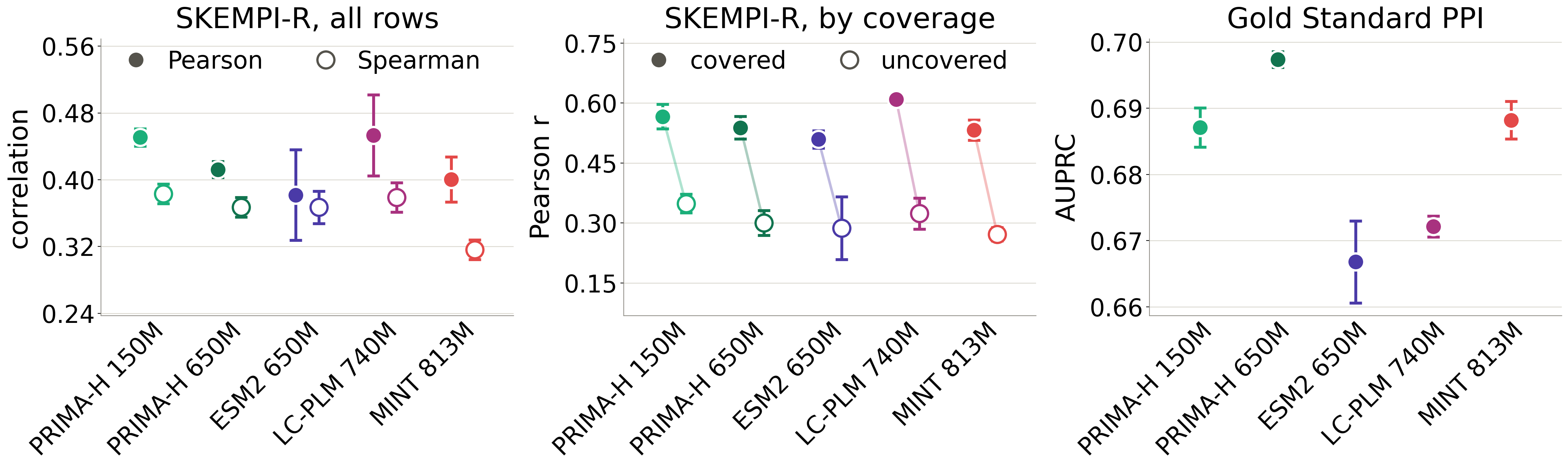}
    \caption{Results of PRIMA-H 650M compared to PRIMA-H 150M, ESM2 650M, LC-PLM 740M and MINT on (a) SKEMPI-R: Pearson and Spearman on out-of-fold pooled predictions; (b) SKEMPI-R Pearson on pooled covered and uncovered rows; (c) AUPRC on Gold Standard PPI.}
    \label{fig:ppiprima650}
\end{figure}

On SKEMPI-R the pooled metrics move the wrong way, as Pearson goes from 0.451 to 0.412 (Figure~\ref{fig:ppiprima650} (a)) and the margin over the null from 9.83\% to 7.40\%, covered and uncovered rows both fall, from 0.566 to 0.538 and from 0.349 to 0.300, so the gap between them widens from 0.22 to 0.24. PRIMA-H 650M is close to ESM2 650M (Pearson 0.412 against 0.382 $\pm$ 0.054, Spearman 0.367 for both). On within-complex ranking instead, $\rho$ rises from 0.152 to 0.162. Its chosen ridge penalties sit inside the search grid, as for every model. On Gold Standard PPI, instead, the model improves from 0.687 to 0.697, against probe spreads of at most 0.003, and is the best model we tested (Table~\ref{tab:ppiclass} in Appendix~\ref{app:ppiclassification}).

\begin{figure}[h]
    \centering
    \includegraphics[width=1\textwidth]{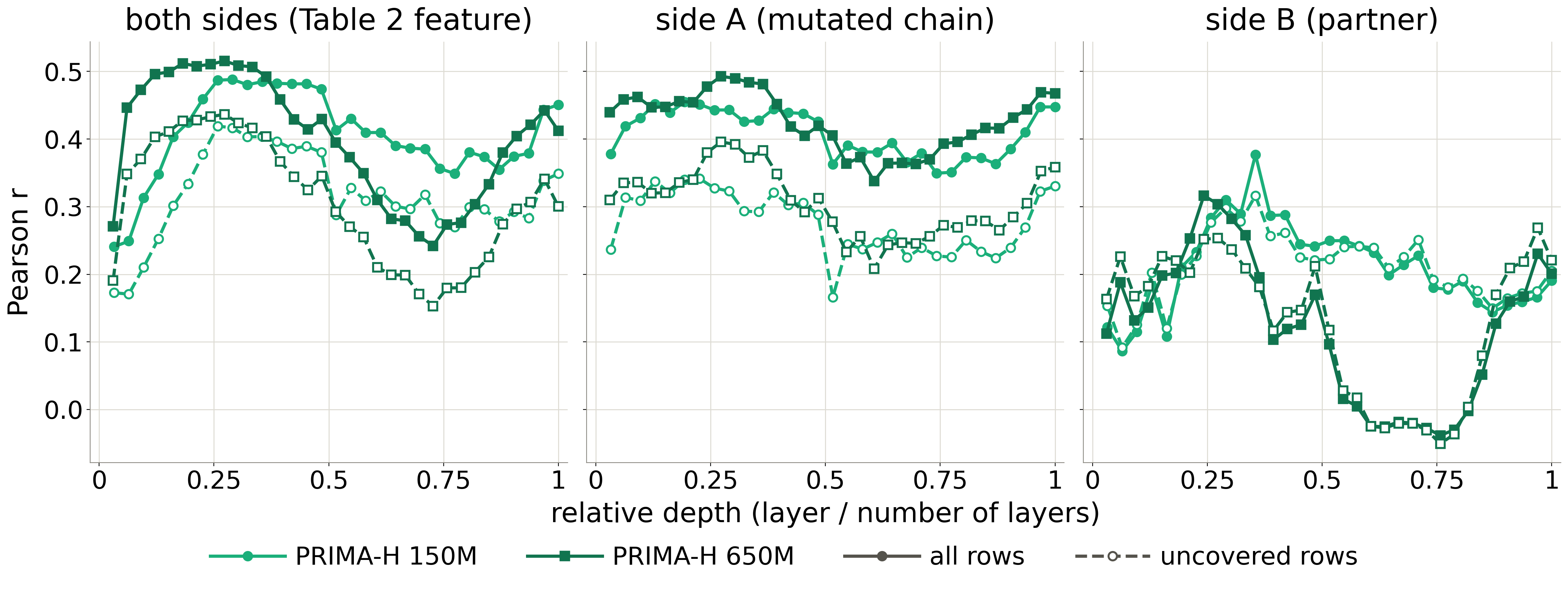}
    \caption{SKEMPI-R Pearson by depth for the two hybrids, probed at every layer with the protocol of Section~\ref{sec:skempir} and plotted against relative depth (layer over number of layers: 31 for PRIMA-H 150M, 33 for 650M). Left: both sides, the feature of Table~\ref{tab:skempir}; centre: side A, the always mutated chain, probed alone; right: side B, its partner, probed alone. Solid lines: all rows; dashed: uncovered rows. Values are means over the five partitions; each model's last layer reproduces Table~\ref{tab:skempir}. Layers are compared on the test folds, so this characterises the representations, not a deployable protocol.}
    \label{fig:layerprobe}
\end{figure}

Part of the explanation lies in how we test: in line with what MINT does, we always read every model at its last layer for all benchmarks. Here, instead, we probe PRIMA-H 150M and 650M at every layer (Figure~\ref{fig:layerprobe}). Both models peak at layer 9 (29\% and 27\% of their depth), and there the 650M is ahead: pooled Pearson 0.516 against 0.488, higher in all five partitions, and 0.437 against 0.417 on uncovered rows, higher in four. Past that layer both fall through the middle of the stack, the 650M much further (to 0.24 against the 150M's 0.35), and recover only partly at the top, which is how the 650M ends below the 150M at its last layer (0.412 against 0.451). The best linearly decodable interaction information is not encoded in the top layers: this is expected, as the last layer is tuned for the MLM task. A disclaimer: layers are selected on the test folds here, so this describes the representations rather than a deployable protocol.

Scaling to 650M makes PRIMA-H a better language model that uses its partner less. In SKEMPI-R side A always has a mutated chain, and in 6{,}180 of the 6{,}706 rows only side A carries a mutation, so side B is the partner's reaction to a change it does not itself carry. Probing the two halves separately (Figure~\ref{fig:layerprobe}) shows what the extra capacity bought and what it cost. At matching relative depths the 650M is ahead of the 150M on side A at 21 of 31 depths (25 of 31 on uncovered rows) and behind on side B at 22 of 31. At layer 9, where both models peak, the 650M's lead is on side A (+0.050 Pearson, all five partitions), not on side B ($-0.006$; $-0.044$ on uncovered rows). From 55\% to 82\% of its depth the 650M's side B carries no linearly decodable signal at all (Pearson between $-0.04$ and $0.02$, with an RMSE worse than the training-mean predictor), where the 150M's still reaches 0.18--0.25. This is consistent with the extra capacity going into representing each chain rather than the relationship between them. The last layer is different: there side B alone is as informative in both models (Pearson 0.20 and 0.19), but adding it to side A lowers the 650M's Pearson by 0.055, in all five partitions, while leaving the 150M's essentially unchanged (+0.003). Read from side A alone, the 650M's last layer scores 0.468, close to the 150M's 0.451: its deficit in Table~\ref{tab:skempir} appears only when both sides are combined.

The training objective explains why the model does this. Masking residues on side A of the wild-type complexes (every side-A residue masked once, in random groups of 15\%, identical for both models), the 650M predicts them better than the 150M (1.62 against 1.79 nats, averaged over the 343 complexes), but it gains less from having side B present at all: removing the partner costs it 0.023 nats against the 150M's 0.045, a difference of $-0.022$ (95\% bootstrap interval over complexes, $-0.031$ to $-0.013$). At the positions where the mutations in SKEMPI sit, mostly at the interface, the partner's effect is too noisy to separate the two models (0.017 against 0.007 nats; interval of the difference $-0.022$ to $+0.041$). A model can lower the masked-language loss either by learning each chain better or by learning how the two chains constrain each other, and the objective pays the same for both. Given more capacity, the larger model appears to have taken the first route, at least away from the mutated positions. However, we cannot rule out that longer training would change this, since PRIMA-H 650M sees about $4\times$ fewer tokens per parameter than PRIMA-H 150M.


\section{Layer profiles and partner removal for the PRIMA mixers at 150M}
\label{app:mixerlayers}

\begin{figure}[h]
    \centering
    \includegraphics[width=1\textwidth]{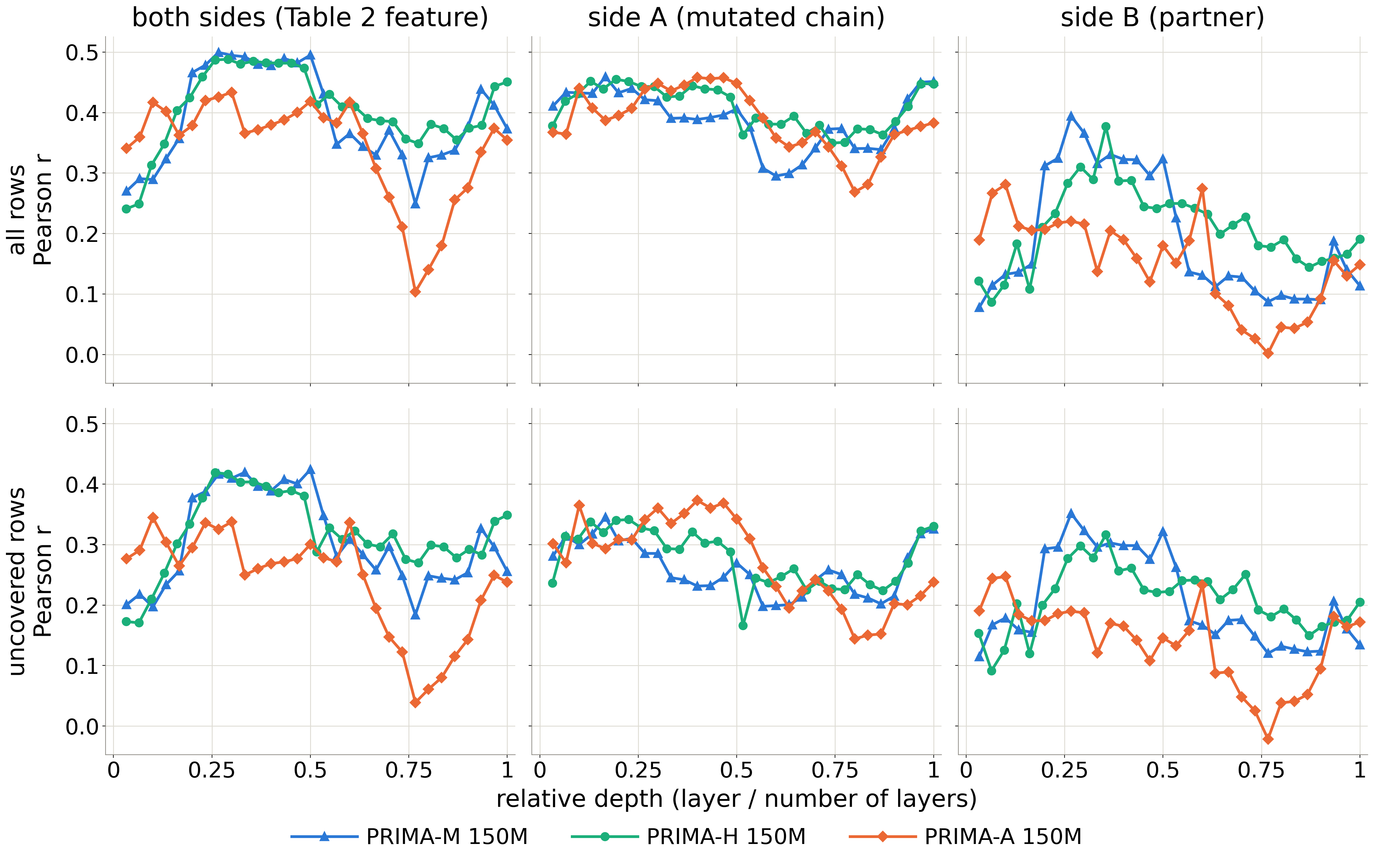}
    \caption{SKEMPI-R Pearson by depth for the three post-trained mixers at 150M, probed at every layer with the protocol of Section~\ref{sec:skempir} and plotted against relative depth (layer over number of layers: 30 for PRIMA-M and PRIMA-A, 31 for PRIMA-H). Columns: both sides, the feature of Table~\ref{tab:skempir}; side A, the always mutated chain, probed alone; side B, its partner, probed alone. Top row: all rows; bottom row: uncovered rows. Values are means over the five partitions; each model's last layer reproduces Table~\ref{tab:skempir}. Layers are compared on the test folds, so this characterises the representations, not a deployable protocol.}
    \label{fig:layerprobe150m}
\end{figure}

Appendix~\ref{app:primah650} probes PRIMA-H at every layer to compare its two scales. Here we apply the same analysis to the three mixers at 150M, all post-trained and reading both chains in one input: every layer is probed with the protocol of Section~\ref{sec:skempir}, on both sides together and on each side alone, and we measure how much each model relies on the partner to predict masked residues of side A. PRIMA-M and PRIMA-A have 30 layers and PRIMA-H 31, so depths are compared as fractions of each stack. At the last layer the profiles reproduce Table~\ref{tab:skempir}: Pearson 0.451 for PRIMA-H, 0.373 for PRIMA-M and 0.354 for PRIMA-A (Figure~\ref{fig:layerprobe150m}).

PRIMA-H's lead over PRIMA-M in Table~\ref{tab:skempir} is a property of the last layer. Both models peak just over a quarter of the way through the stack, PRIMA-M at layer 8 and PRIMA-H at layer 9, and there they are level: Pearson 0.500 against 0.488, with PRIMA-M ahead in three of five partitions, and 0.416 against 0.417 on uncovered rows. Past the middle of the stack PRIMA-M falls further than PRIMA-H (to 0.25 against 0.35 at three quarters of the depth) and recovers less at the top, ending 0.078 behind at the last layer in all five partitions. PRIMA-A is behind PRIMA-H at 25 of 30 depths; at layer 9, the best layer of both, it is behind by 0.055 (0.434 against 0.488), and by 0.079 on uncovered rows, in all five partitions.

Probing each side alone shows where the differences lie. At the best layers the mixers are close on the mutated chain, PRIMA-A's side A level with PRIMA-H's (+0.005) and PRIMA-M's slightly behind ($-$0.022), and far apart on the partner. At the last layer PRIMA-M's side A matches PRIMA-H's (+0.004), while PRIMA-A's is 0.065 behind, in all five partitions. A signal in side B shows that the change on side A reaches the partner's representation; the partner-removal test below asks the reverse, whether the partner helps the model predict side A. PRIMA-A's side B is behind PRIMA-H's at 24 of 30 depths, by 0.095 at layer 9 in all five partitions, and carries no linearly decodable signal between 70\% and 87\% of its depth (Pearson 0.00--0.05); adding it improves PRIMA-A's probe at only 3 of 30 layers, and lowers it by 0.047 on average. PRIMA-M's side B is stronger than PRIMA-H's around its best layer (+0.084, all five partitions) but falls to about 0.1 in the upper half of the stack: at the last layer it is 0.077 behind, and adding it lowers PRIMA-M's Pearson by 0.078 in all five partitions, the pattern of PRIMA-H 650M (Appendix~\ref{app:primah650}).

The training objective separates the mixers more sharply. Masking residues on side A of the wild-type complexes as in Appendix~\ref{app:primah650}, the three predict them about equally well (1.78, 1.79 and 1.81 nats for PRIMA-M, PRIMA-H and PRIMA-A), but only the mixers with attention use the partner to predict them: removing it costs PRIMA-H 0.045 nats and PRIMA-A 0.044, against 0.003 for PRIMA-M (95\% interval $-$0.002 to 0.008). PRIMA-A gains as much as PRIMA-H on average over complexes (0.044 nats), but not on the longer ones: below the median length of 392 residues it gains 0.071 nats against 0.059 for PRIMA-H, above it 0.015 against 0.030, and on the longest quarter (634 to 3{,}397 residues) 0.006 against 0.028. The wrong-partner test of Appendix~\ref{app:apart-joined} points the same way: a wrong partner costs post-trained PRIMA-H 0.045 Pearson on SKEMPI-R, PRIMA-A 0.029 and PRIMA-M 0.017.

Mid-stack, PRIMA-M encodes the complex as well as PRIMA-H for this probe, but its partner's signal fades in the upper layers, and it does not use the partner to predict masked residues. PRIMA-A uses the partner as PRIMA-H does on short complexes but much less on long ones, and its representation of the partner carries less signal than PRIMA-H's at almost every depth. At the last layer, the one every benchmark reads, PRIMA-M's side A alone scores 0.451, level with PRIMA-H, and adding the partner's half costs it 0.078 in every partition, against nothing for PRIMA-H (+0.003); PRIMA-A trails mostly on the mutated chain. As in Appendix~\ref{app:primah650}, layers are compared on the test folds, so this describes the representations rather than a deployable protocol.


\section{Effect of post-training and input format}
\label{app:posttraining}

This appendix details the effect of the post-training phase on PRIMA variants, as well as the effect of input format to feed the single-sequence models. Section~\ref{app:input} gives the exact input of each model. Section~\ref{app:posttraining-effect} compares every PRIMA model before and after post-training, both read with the chains in one input, so only the weights change. Section~\ref{app:apart-joined} compares, for every single-sequence model, the chains encoded apart with the chains in one input, so only the input changes. Probes, folds, seeds and readouts are those of Sections~\ref{sec:skempir} and~\ref{sec:ppiclassification}.

\subsection{How each model reads a pair}
\label{app:input}

PPI models naturally handle protein complexes: post-trained PRIMA reads \texttt{<cls> A <inter><cls> B}, the format it was post-trained on, and MINT couples the two chains through its cross-attention blocks. Single-sequence models instead are never trained on complexes, and need to be handled appropriately: ESM2 and LC-PLM are fed concatenated inputs as \texttt{<cls> A <eos> <cls> B <eos>}. To assess the effect of post-training, we test pre-trained PRIMA models on the PPI benchmarks: pre-trained PRIMA is fed \texttt{<cls> A <cls> B}, since it has not learnt the \texttt{<inter>} token and was never trained on \texttt{<eos>}. In every case each side is mean-pooled over its own residues, special tokens excluded, and the two vectors are concatenated. Joined inputs are long: 72\% of Gold Standard PPI training pairs exceed the 1{,}024-token crop ESM2 was trained with.

\subsection{Post-training on pairs}
\label{app:posttraining-effect}

\begin{figure}[h]
    \centering
    \includegraphics[width=\textwidth]{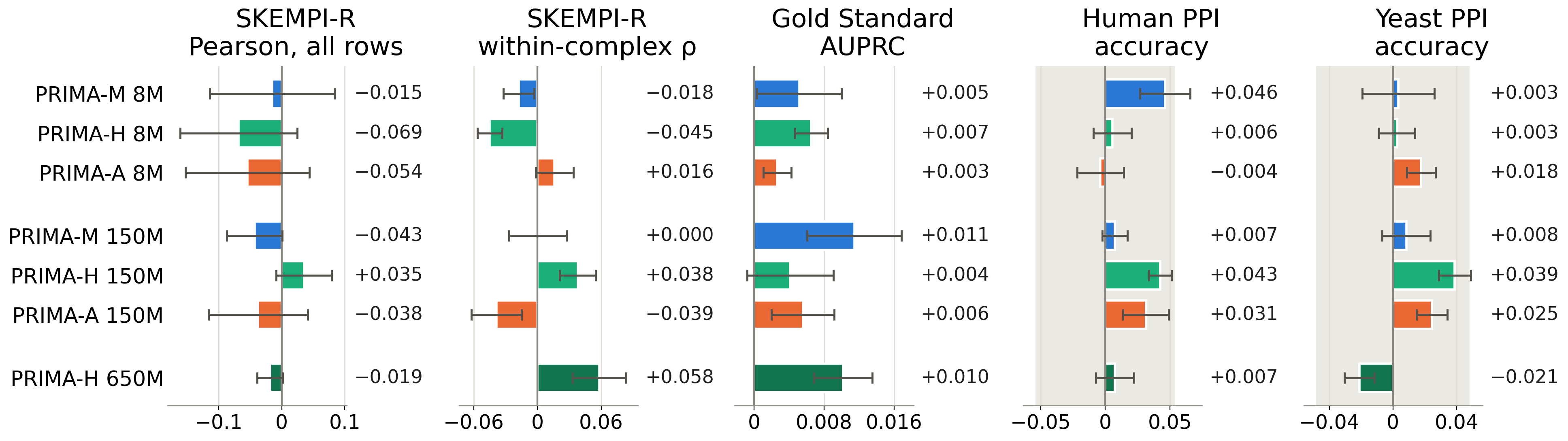}
    \caption{Effect of post-training on pairs for every PRIMA model on the metrics of the main text: post-trained minus pre-trained, both read with the two chains in one input. Whiskers combine the two spreads as $\sqrt{\mathrm{SD}_{\text{pre}}^2 + \mathrm{SD}_{\text{post}}^2}$, which overstates the spread of the SKEMPI-R differences, since both are measured on the same five partitions. Grey band: the 95\% interval from the choice of test pairs (Human $n = 180$, Yeast $n = 394$).}
    \label{fig:posttraining_deltas}
\end{figure}

Figure~\ref{fig:posttraining_deltas} shows the change from pre-trained to post-trained for every PRIMA model. On Gold Standard PPI, post-training raises AUPRC for all seven models, by 0.003 to 0.011, against a spread across probe repeats of at most 0.004. On Human PPI and Yeast PPI every change lies within the $\pm0.05$ from the choice of test pairs, so these benchmarks cannot resolve the effect.

On SKEMPI-R, post-training separates the mixers at 150M. PRIMA-H gains on both metrics: Pearson rises from 0.415 to 0.451, in all five partitions, and within-complex Spearman by 0.038. PRIMA-A loses on both, by 0.038 in Pearson and 0.039 in within-complex Spearman. PRIMA-M sits in between: its within-complex Spearman does not move, and its Pearson falls by 0.043, but the fall comes from the 526 rows where both sides carry a mutation, on which it drops by 0.212; on the other 6{,}180 rows it gains 0.033 in all five partitions, as PRIMA-H does (+0.031), while PRIMA-A loses 0.020. At 8M, post-training lowers SKEMPI-R Pearson for all three mixers, consistent with the benchmark not separating models at that scale (Section~\ref{sec:skempir-results}). At 650M, PRIMA-H loses 0.019 in Pearson but gains 0.058 in within-complex Spearman, the largest gain of any model. On SKEMPI-R at 150M and above, post-training on pairs helps the hybrid and hurts pure attention, and for the hybrids its clearest effect is on ranking mutations within a complex.

\subsection{Chains apart or in one input}
\label{app:apart-joined}

\begin{figure}[h]
    \centering
    \includegraphics[width=0.85\textwidth]{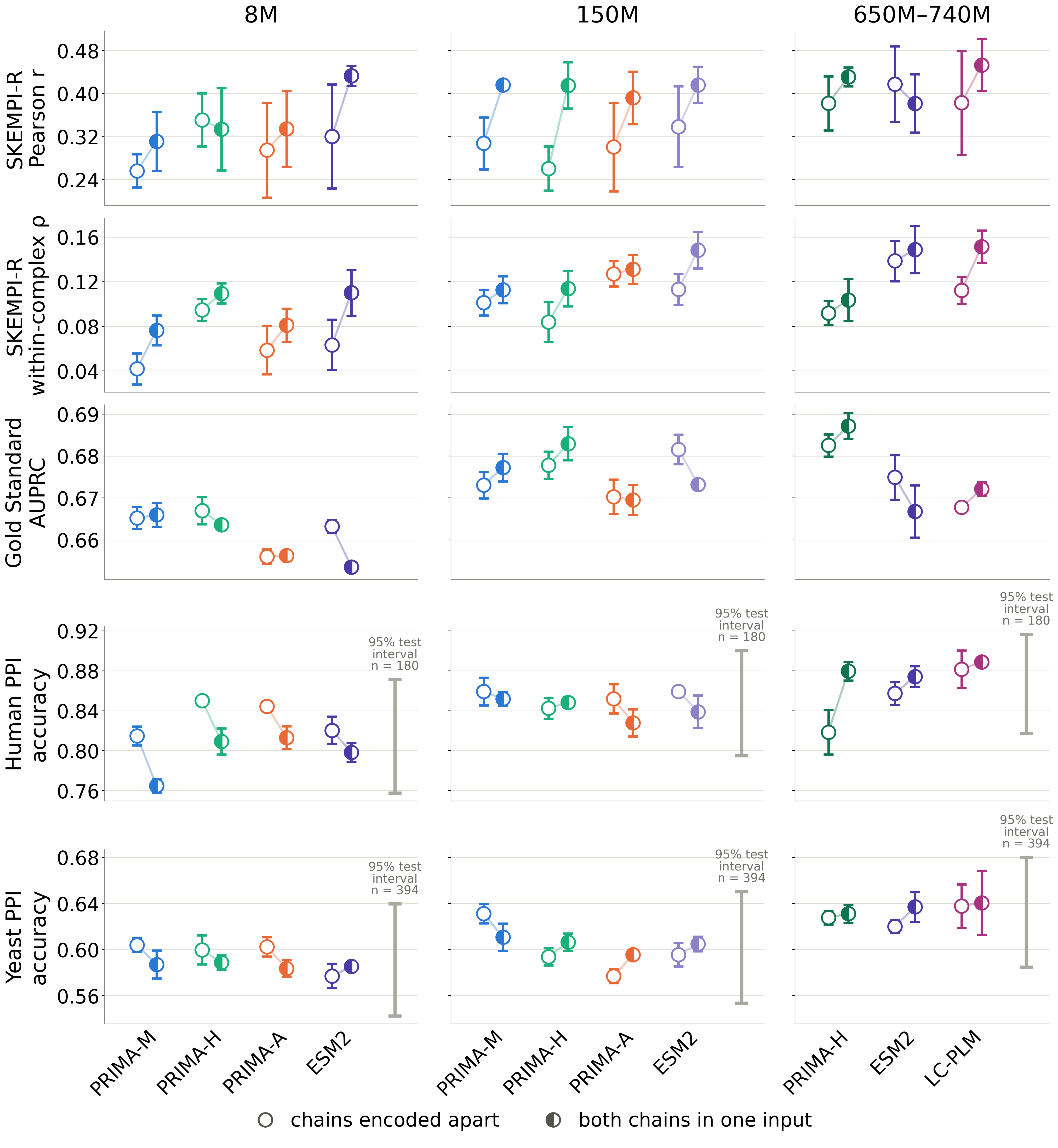}
    \caption{Every single-sequence model never trained on pairs, with the two chains encoded apart (hollow) or in one input (half-filled), on the metrics of the main text. Mean and standard deviation over the five partitions (SKEMPI-R) or three probe repeats (PPI benchmarks). Grey bars: the 95\% interval from the choice of test pairs.}
    \label{fig:input_apart_joined}
\end{figure}

Reading both chains in one input helps most encoders on SKEMPI-R (Figure~\ref{fig:input_apart_joined}). Pearson rises for 9 of the 11 models never trained on pairs, by up to 0.155 (PRIMA-H 150M, from 0.261 to 0.415), and within-complex Spearman rises for all 11, by 0.004 to 0.047. Feeding the models the chains apart, the side without a mutation has the same embedding in the wild type and the mutant, so on the 6{,}180 rows where only one side is mutated half of the feature vector is zero: the ridge probe trained on top of the feature vector can thus learn to ignore the second half. Instead, using joined sequences, that side's embedding can change with its partner. MINT's own ESM2 baseline encodes the chains apart. Two models have a higher Pearson apart: PRIMA-H 8M (0.351 against 0.334) and ESM2 650M (0.417 against 0.382).

On Gold Standard PPI, one input changes PRIMA and LC-PLM by $-0.003$ to $+0.005$ but lowers ESM2 at every size, by 0.008 to 0.010, consistent with most joined pairs exceeding ESM2's training length, past which its perplexity rises (Section~\ref{sec:perplexityresults}). On Human PPI and Yeast PPI the changes, up to 0.06, are about the size of the $\pm0.05$ from the choice of test pairs.

The main text reads every model with both chains in one input because it is the better input for most models on SKEMPI-R, and because it is the only input under which pre-trained and post-trained PRIMA differ in their weights alone. For PRIMA-H 150M, reading the chains together is worth more on SKEMPI-R than post-training on pairs: +0.155 Pearson against +0.035. A good score from one joined input is not by itself evidence that an encoder models the interaction, since it may come from the presence of any second chain rather than from this partner. To test this at 150M, we keep side A and its mutation, replace side B with a protein of similar length (within 20\%) from an unrelated complex, in three random draws, and read every model with the two chains in one input. For ESM2 150M a wrong partner scores as well as the true one on SKEMPI-R (Pearson 0.423 against 0.416), and pre-trained PRIMA-M and PRIMA-A keep most of their gain over the chains apart (0.403 against 0.416, and 0.377 against 0.392). Pre-trained PRIMA-H is the exception: a wrong partner removes its whole gain (0.244 against 0.415; 0.261 apart). After post-training, every PRIMA model scores lower with a wrong partner: 0.356 against 0.373 for PRIMA-M, 0.406 against 0.451 for PRIMA-H, and 0.325 against 0.354 for PRIMA-A.

\section{Implementation details}

\subsection{Architecture details}
\label{app:arch}
This section elaborates on Section~\ref{sec:architecture}. We build three PRIMA variants: PRIMA-M as a stack of state-space layers, PRIMA-A as a stack of self-attention layers, PRIMA-H as a hybrid stack of sequential state-space and self-attention layers. In order to have a parameter count for all variants as close as possible to 8M and 150M, and to have the least possible spread across the variants' size, we tune the number of layers and MLP ratio. This will result in the variants having different specifications. To test how further scale buys performance on PPI representation, we also train PRIMA-H 650M: see Appendix~\ref{app:primah650}.

\begin{itemize}[leftmargin=1.2em, topsep=2pt, itemsep=3pt, parsep=0pt, partopsep=0pt]
    \item \textbf{PRIMA-M}: a stack of $N$ bidirectional Mamba2 blocks, a token embedding layer, and an LM head tied to the embedding. Within each block the forward and reverse Mamba share their input and output projections, as in LC-PLM, and their outputs are summed; only the causal convolution and the SSM parameters are duplicated, so the reverse direction doubles the sequence-mixing compute while adding under $0.2\%$ to the parameter count. We choose a bidirectional architecture because bidirectional encoders outperform causal models on representation tasks, and because a causal Mamba would give an asymmetric PPI representation: with the two chains concatenated, no position in chain A could ever see chain B, while every position in B sees all of A. Bidirectionality preserves $O(L)$ scaling.
    
    \item \textbf{PRIMA-A}: the same block wiring with every mixer replaced by full non-causal self-attention, computed with FlashAttention over packed variable-length sequences so padding is excluded. Contrary to state-space layers, attention has no notion of order and RoPE are mandatory. Because an attention mixer holds fewer parameters than a Mamba2 mixer at equal width, we widen the gated MLP to land on the same parameter count, rather than changing depth or model width.

    \item \textbf{PRIMA-H}: the PRIMA-M stack with one in every $k$ interior blocks replaced by the PRIMA-A attention block; $k$ is chosen to have around 15--20\% of attention layers, following the methods in \citet{nemotronh}. The first and last blocks are always state-space, so the representation read by the LM head and by every downstream probe is produced by an SSM layer. Following hybrid language models that omit positional encodings on the grounds that their state-space layers supply position \citep{jamba}, the attention layers in PRIMA-H use none. However, those models are causal and attention can recover order from the mask alone \citep{haviv}; PRIMA-H is bidirectional, so attention without PE is permutation-equivariant and the state-space layers are its only possible source of order. Cost is $O(L)$ in the state-space layers and $O(L^2)$ in the attention layers, so PRIMA-H's cost curve lies between the two pure stacks and approaches PRIMA-A's only at lengths where the attention term dominates.
\end{itemize}

All three variants share the tokenizer, token embedding, tied LM head, pre-norm residual wiring with RMSNorm and fused add-norm, fp32 residual accumulation, and a gated MLP in every block; only the mixer and the width/depth adjustments above differ. Measured parameter counts are $153.2$M (PRIMA-M), $153.2$M (PRIMA-H) and $152.5$M (PRIMA-A) at the 150M scale, and $7.8$M, $8.2$M and $7.7$M at 8M. Further details in Table~\ref{tab:arch} of Section~\ref{sec:architecture}.

\subsection{Training Strategy}
\label{app:trainingstrategy}

\begin{itemize}[leftmargin=1.2em, topsep=2pt, itemsep=3pt, parsep=0pt, partopsep=0pt]
    \item \textbf{Pre-training}: all PRIMA variants are pre-trained for 10 epochs, corresponding to $\sim$190B tokens. At the beginning of each epoch, one UniRef90 member of each UniRef50 cluster is sampled randomly. A random 2\% subset of UniRef50 is held out as a validation set to monitor the training process. The learning rate (LR) schedule follows a warm-up - stable - decay (WSD) approach, with 2\% warm-up and 10\% linear decay to 1\% of the peak LR value. The optimal peak LR is searched for every model, and chosen to be as close as possible at each scale to eliminate any possible confound. The peak LR for PRIMA-A 150M is $7\!\times\!10^{-4}$, smaller than the $9\!\times\!10^{-4}$ used by PRIMA-M and PRIMA-H, as this resulted in a marginally lower loss. The weight decay is set to 0.05. Before the linear LR decay, PRIMA 8M variants showed clear signs of saturation, with both training and validation loss not having improved for the last 3 epochs; on the contrary, PRIMA 150M variants' loss was still decaying and they would benefit from longer training. No sign of overfitting is ever detected.
    
    \item \textbf{Post-training}: all PRIMA variants are post-trained for 2 epochs on 96M PPI pairs from STRING, corresponding to $\sim$165B tokens. The 96M PPI pairs are curated by the MINT team, and include exclusively physically interacting proteins. The training and validation split are also taken from MINT, with 250k PPI pairs held out as a validation set. All parameters of the models are unfrozen and updated. The LR schedule follows a WSD approach, with 2\% warm-up and 15\% linear decay to 1\% of the peak LR value; the longer decay showed marginally better final loss. The weight decay is set to 0.1, twice as high as during pre-training to prevent memory loss. Before the linear LR decay, no PRIMA variants showed signs of saturation in either training or validation loss; the effect was more evident for the PRIMA 150M variants; whether they would benefit from longer training would require a dedicated analysis given the potential catastrophic forgetting. No sign of overfitting is ever detected. The sequences constituting a PPI pair are concatenated before being fed to the models, as described in Section~\ref{sec:architecture}.
\end{itemize}

Both pre-training and post-training implement a MLM loss task, following the BERT protocol and masking 15\% of the input tokens. To ensure proper GPU utilization and minimize padding, batches are set by a fixed token budget, with maximum batch size of 256. An input longer than a fixed limit, 62{,}000 tokens at 150M and 25{,}000 at 650M, is cropped to a random window of that length; in a pair, the longer chain is cropped first. At 650M this crops about 0.0003\% of the pre-training sequences and about 0.001\% of the post-training pairs, removing 0.006\% of the tokens in either phase. At 150M no pre-training sequence reaches the limit, and no post-training pair did in a random 5\% sample of STRING; at 8M the limits, 450{,}000 and 200{,}000 tokens, exceed every input. The parameters are tuned to optimize the validation loss. The hyper-parameters per model are detailed in Table~\ref{tab:trainhparams}.

\begin{table}[t]
\centering
\small
\caption{Training hyperparameters. Everything not listed is shared by every run: MLM with 15\% masking, WSD schedule with 2\% warmup and linear decay to 1\% of the peak over the final 10\% (pre-training) or 15\% (post-training) of steps, AdamW with $\beta = (0.9, 0.95)$, weight decay $0.05$ (pre-training) or $0.1$ (post-training), gradient clipping $1.0$, bf16, and token-budget batching capped at 256 sequences per device-batch. Per scale, the three variants differ only in the pre-training peak LR at 150M, tuned per variant.}
\label{tab:trainhparams}
\begin{tabular}{llrr}
\toprule
scale & setting & pretrain (UniRef50, 10 ep) & post-train (STRING, 2 ep) \\
\midrule
\multirow{3}{*}{8M}
 & token budget per device & 450{,}000 & 450{,}000 \\
 & GPUs $\times$ grad.\ accum. & $2$ & $2$ \\
 & peak LR & $1\!\times\!10^{-3}$ & $3\!\times\!10^{-4}$ \\
\midrule
\multirow{3}{*}{150M}
 & token budget per device & 62{,}000 & 62{,}000 \\
 & GPUs $\times$ grad.\ accum. & $8$ & $8$ \\
 & peak LR & $9\!\times\!10^{-4}$ (M, H), $7\!\times\!10^{-4}$ (A)
           & $2\!\times\!10^{-4}$ \\
\midrule
\multirow{3}{*}{650M}
 & token budget per device & 25{,}000 & 25{,}000 \\
 & GPUs $\times$ grad.\ accum. & $16$ & $16$ \\
 & peak LR & $6\!\times\!10^{-4}$ & $1.5\!\times\!10^{-4}$ \\
\bottomrule
\end{tabular}
\end{table}

\section{SKEMPI-R: details}
\label{app:skempir}

This Appendix elaborates on Section~\ref{sec:skempir}. SKEMPI 2.0 \citep{jankauskaite2019skempi} is a standard benchmark for binding affinity: 7{,}085 mutations across 345 complexes with $\Delta\Delta G$ acquired experimentally. The SKEMPI 2.0 set processed by MINT holds 6,706 mutants (4,947 single-point) across 343 complexes. A common protocol is to randomly assign complexes (complex-disjoint) to three folds following the approach in \citet{nere}, that the authors of MINT replicated. However, we find the protocol itself as well as the implementation from the MINT team have four defects.

\begin{itemize}[leftmargin=1.2em, topsep=2pt, itemsep=3pt, parsep=0pt, partopsep=0pt]
    \item \textbf{MINT's split is an unseeded, unstratified shuffle.} MINT's pipeline randomly assigns complexes to three folds following the approach in \citet{nere}; however, the assignment is done with an unseeded shuffle, so the runs cannot be reproduced and results cannot be compared. Moreover, in the split we obtained, one fold's test $\Delta\Delta G$ spread is 1.40$\times$ narrower than its own training folds' and its mean is shifted by 0.404~kcal/mol. A correlation is bounded by the target's spread, so that fold depresses every model's score so much that it ends up determining the ranking of the models. Simulating the same procedure, a plain complex-disjoint shuffle produces a fold at least as damaged 45\% of the time, meaning the protocol fails around half the time.
    
    \item \textbf{Complex-disjoint splitting leakage.} 72.9\% of all MINT's test rows have a chain that is $\geq$90\% identical to a chain seen when training the probe, and 41.4\% have an exactly identical one. The clearest case: four of the five largest entries (1CHO, 3SGB, 1R0R, 1PPF; 1{,}133 rows, $\sim$17\% of the benchmark) are four different serine proteases assayed against the same OMTKY3 inhibitor, so holding out one of those complexes results in hundreds of rows with a mutation at the same positions of an identical chain in training. The complexes are still different, but a simple lookup table that predicts a test row by the mean $\Delta\Delta G$ of the same mutation, on a homologous chain, seen in a different complex in training (no model, no sequence) can answer 6\% to 39\% of a fold's test rows, 1{,}553 of the 6{,}706 rows overall. Scored on those rows exclusively, it reaches Pearson 0.479, inside the range that the trained models achieve on the same rows. It is apparent that for about a quarter of MINT's test rows a value recalled from training is enough, which helps explain why single-sequence models such as ESM2 stay competitive. This is not accounted for in the MINT paper.
    
    \item \textbf{Per-fold correlations are averaged across incomparable scales.} MINT reports the mean correlation across the folds. However, a draw has at least one unhealthy fold in $\Delta\Delta G$ spread 45\% of the time, so a fixed RMSE is worse than useless on one fold and respectable on another, and averaging correlations gives a narrow-spread fold a full one-third vote. Scoring within a fold also re-centres and re-scales inside it, which forgives a model whose predictions are on mutually inconsistent scales across folds. Also, a correlation is invariant to rescaling the prediction vector. Scoring each fold separately grants the model a separate intercept and slope in every fold, for free. Pooling grants it one, shared across all folds. A deployed model has one. Over the three folds we obtained with this approach, averaging per-fold Pearson rather than pooling the out-of-fold predictions inflates the performance of every model.

    \item \textbf{Pooled Pearson measures mostly the wrong variance.} 62\% of $\Delta\Delta G$ variance in SKEMPI is within complex, so even a correctly pooled correlation is dominated by ranking complexes against one another rather than ranking mutations within a complex, which is one of the questions of interest.

\end{itemize}

For these reasons, we build a revised version of this benchmark: SKEMPI-R. We use the following approach:

\begin{itemize}[leftmargin=1.2em, topsep=2pt, itemsep=3pt, parsep=0pt, partopsep=0pt]
  \item \textbf{Moment-matched folds.} The health of a fold is determined by three per-fold metrics: row count, $\sum (\Delta\Delta G)$ and $\sum (\Delta\Delta G)^2$. Matching those makes every fold have the same mean and spread as its own training set by construction. We start from a random complex-disjoint assignment and move one complex at a time, accepting moves that reduce the squared deviation of those three totals from their targets, with annealing. If successful, this should get a spread ratio close to 1 and the mean gap close to 0. Across five seeds our folds reach a spread ratio of 0.988--1.013, a mean gap of at most 0.026~kcal/mol. MINT's folds reach spread ratios of 0.795–1.397 and mean gaps of up to 0.489 kcal/mol. This strategy does not carry any information about which input maps to which label. All five partitions are seeded and recorded.

  \item \textbf{Five seeded partitions.} Every partition is saved with its seed. We check that different seeds give genuinely different splits rather than converging on one. The fraction of complexes sitting in the same fold is 0.37 across the five seeds, with 0.37 expected after matching fold labels for unrelated splits. The five partitions are therefore close to independent draws. For each partition, all predictions are pooled into one vector to extract the correlation.
  
  \item \textbf{Four reported quantities.} We report both pooled Pearson and Spearman; the percentage improvement in RMSE over a do-nothing predictor that returns the training mean, reported in kcal/mol over the entire dataset; the mean within-complex Spearman, which measures within-complex ranking directly. 
  
  \item \textbf{A memorisation split.} As mentioned, complex-disjoint splits still suffer from homologous chains leakage. To address this, we split the test rows by whether the same substitution, at the same position of a homologous chain, occurs anywhere in that fold's training rows (referred to as covered rows) and report Pearson and Spearman correlation coefficients on both subsets, using the same folds and the same fitted probes. On the covered rows a model can score by recalling a value it has already seen; on the uncovered rows it cannot, so a margin that survives there is attributable to the representation rather than to recall. Every model loses ground between the two subsets, so this measures degree rather than drawing a clean line. The uncovered rows are not free of homology in general: they are free only of this particular leak, since a mutated chain may still resemble a training chain while carrying different mutations.

\end{itemize}

To rank the models, we probe the last layer's frozen embeddings with ridge regression rather than an MLP. This is done for three main reasons. 1) Ridge measures the embeddings and what they encode linearly, not the probe; also, it has a closed form solution, so it brings no initialisation randomness. 2) SKEMPI has 6{,}706 data points, and given the embedding size of each model, the MLP probe used by MINT ends up having millions of parameters training on $\sim$4{,}500 rows: easy to overfit. 3) Ridge is fairer across models of different widths, has only one scalar penalty, and it does not add capacity to the probe. However, ridge is linear, and can measure only what can be linearly decoded from the embeddings; a better probe could extract more information if tuned properly. The spread we report comes from the different folds, not different initialisation seeds. Features are standardised with statistics from the training fold only; targets are left in kcal/mol, so predictions and RMSE need no back-transformation. For each model independently, the ridge penalty is chosen inside each training fold by grid search over 20 log-spaced values from $3.16$ to $10^{7}$, using an inner 5-fold split that is complex-disjoint like the outer folds. No selected penalty fell at either end of the grid. The results are shown in Table~\ref{tab:skempir-subsets}.

\begin{table}[h]
\centering
\caption{SKEMPI-R, split by whether the same mutation appears on a homologous chain in that fold's training rows (1{,}763 covered and 4{,}943 uncovered of 6{,}706, averaged over partitions). Same folds and same fitted probes as Table~\ref{tab:skempir}; mean $\pm$ standard deviation over five seeded partitions. PRIMA models are post-trained; ESM2 and LC-PLM receive both chains in one input. The best mean in each block is bold.}
\label{tab:skempir-subsets}
\small
\begin{tabular}{lcccc}
\toprule
& \multicolumn{2}{c}{Pearson} & \multicolumn{2}{c}{Spearman} \\
\cmidrule(lr){2-3}\cmidrule(lr){4-5}
model & covered & uncovered & covered & uncovered \\
\midrule
PRIMA-M 8M & 0.409 $\pm$ 0.043 & 0.220 $\pm$ 0.059 & 0.394 $\pm$ 0.019 & 0.223 $\pm$ 0.029 \\
PRIMA-H 8M & 0.337 $\pm$ 0.041 & 0.208 $\pm$ 0.034 & 0.334 $\pm$ 0.018 & 0.215 $\pm$ 0.018 \\
PRIMA-A 8M & 0.332 $\pm$ 0.024 & 0.245 $\pm$ 0.066 & 0.358 $\pm$ 0.014 & 0.274 $\pm$ 0.024 \\
ESM2 8M    & \textbf{0.496} $\pm$ 0.034 & \textbf{0.386} $\pm$ 0.017 & \textbf{0.414} $\pm$ 0.025 & \textbf{0.308} $\pm$ 0.014 \\
\midrule
PRIMA-M 150M & 0.525 $\pm$ 0.029 & 0.255 $\pm$ 0.032 & 0.482 $\pm$ 0.025 & 0.267 $\pm$ 0.015 \\
PRIMA-H 150M & 0.566 $\pm$ 0.030 & \textbf{0.349} $\pm$ 0.023 & 0.515 $\pm$ 0.016 & \textbf{0.318} $\pm$ 0.024 \\
PRIMA-A 150M & 0.485 $\pm$ 0.031 & 0.238 $\pm$ 0.041 & 0.461 $\pm$ 0.020 & 0.232 $\pm$ 0.037 \\
ESM2 150M    & 0.521 $\pm$ 0.035 & 0.330 $\pm$ 0.026 & 0.493 $\pm$ 0.029 & 0.302 $\pm$ 0.008 \\
PRIMA-H 650M & 0.538 $\pm$ 0.028 & 0.300 $\pm$ 0.031 & 0.479 $\pm$ 0.019 & 0.312 $\pm$ 0.017 \\
ESM2 650M    & 0.510 $\pm$ 0.022 & 0.287 $\pm$ 0.079 & 0.505 $\pm$ 0.021 & 0.290 $\pm$ 0.029 \\
LC-PLM 740M  & \textbf{0.609} $\pm$ 0.011 & 0.324 $\pm$ 0.039 & \textbf{0.556} $\pm$ 0.029 & 0.291 $\pm$ 0.011 \\
MINT 813M    & 0.533 $\pm$ 0.025 & 0.272 $\pm$ 0.017 & 0.462 $\pm$ 0.032 & 0.241 $\pm$ 0.012 \\
\bottomrule
\end{tabular}
\end{table}

\begin{figure}[h]
    \centering
    \includegraphics[width=0.85\textwidth]{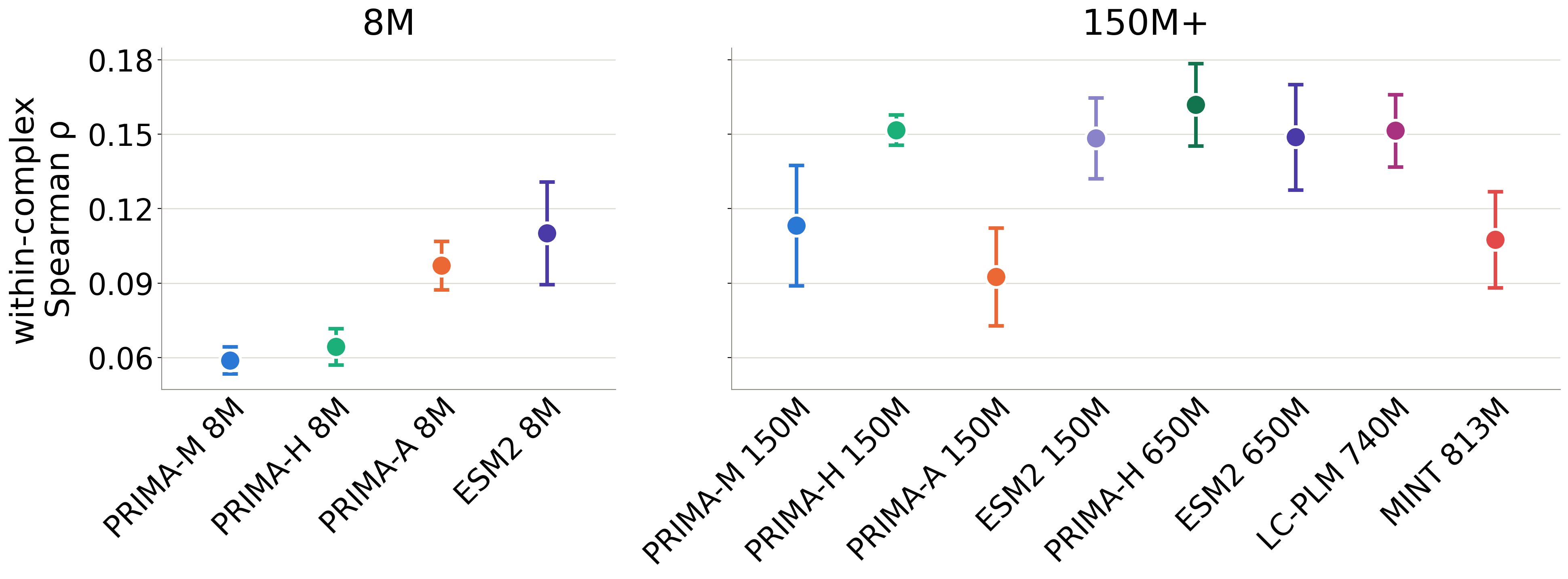}
    \caption{within-complex Spearman $\rho$ on SKEMPI-R: the Spearman correlation between predicted and measured $\Delta\Delta G$ within each complex with at least five mutations, averaged over complexes (the within-complex column of Table~\ref{tab:skempir}). It measures how well a model ranks the mutations of one complex. Mean and standard deviation over the five seeded split partitions. (a) reports the correlation coefficient mean and standard deviation for PRIMA 8M and ESM2 8M; (b) reports the correlation coefficient mean and standard deviation for PRIMA 150M, PRIMA-H 650M, ESM2 150M / 650M, LC-PLM 740M and MINT.}
    \label{fig:skempir_within_complex_big}
\end{figure}

Around 40\% of SKEMPI entries are not dimers: \texttt{ABC\_DE} has five chains across two sides of one interface. Following MINT, we glue the chains of each side into a single sequence, so every complex is presented as exactly two sides, joined as described in Appendix~\ref{app:input}. This is the only input form all four model families can agree on, and it is what we report. Concatenating each chain on each side of multimers with \texttt{<inter>} buys marginal gains for PRIMA-H 150M over all pooled rows, and would make it harder to compare with the other models tested. For every model, the features are the difference between the wild-type and mutant embeddings of the same complex, computed with an identical readout on both: each side is mean-pooled over its own residues and the two vectors are concatenated, giving $2 \times d_{model}$. PRIMA, ESM2 and LC-PLM read the two sides in one input and MINT through its cross-attention, so each side's representation is computed in the presence of the other. Appendix~\ref{app:apart-joined} compares this with the two sides encoded apart. No sequence is cropped for any model. All models are read out at their final layer.

\section{SKEMPI: MINT's protocol}
\label{app:skempimint}

This Appendix shows the performance of PRIMA over SKEMPI with MINT's protocol. The probe follows their downstream setup. For each model, features are the difference between the wild-type and mutant embeddings taken from the final layer, with each side mean-pooled over residues excluding padding and the two sides concatenated ($2 \times d_{\text{model}}$). Features are standardised and the $\Delta\Delta G$ targets power-transformed, both fitted on the training fold alone. The probe is scikit-learn's \texttt{MLPRegressor} with one hidden layer of width 640 and ReLU, fitted by Adam at a fixed learning rate of $10^{-3}$ with a weight penalty of $10^{-4}$, mini-batches of 200, and at most 100 passes over the training fold. Each fold is fitted three times from different initialisations, and we report the mean across the three folds, weighted by each fold's number of test rows, with the pooled standard deviation, as in MINT's paper; this is the averaging that Section~\ref{sec:skempir} identifies as a defect, reproduced here deliberately so the comparison is on MINT's terms. Finally, pair-trained models see both chains in one forward pass and single-chain models do not, which is MINT's own convention: their wrapper pools each chain from the joint forward, while their ESM-2 baseline encodes each chain independently and concatenates. We reproduce that split: the point of this appendix is to change only the model.

\begin{figure}[h]
    \centering
    \includegraphics[width=0.40\textwidth]{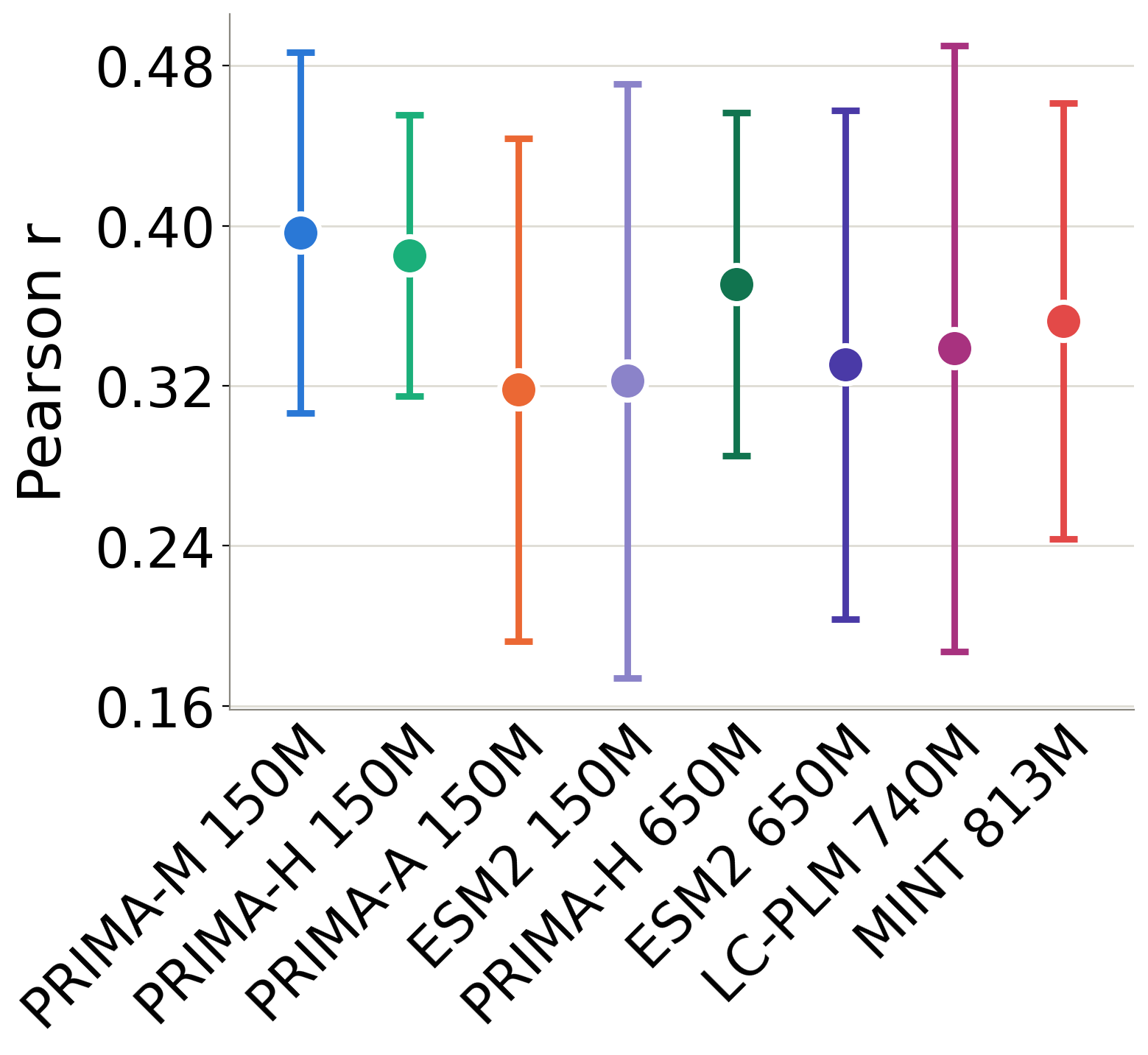}
    \caption{Results of PRIMA-M 150M, PRIMA-H 150M, PRIMA-A 150M, ESM2 150M, PRIMA-H 650M, ESM2 650M, LC-PLM 740M and MINT on SKEMPI with MINT's protocol. ESM2 and LC-PLM encode the two chains apart, as MINT's own baselines do. A scikit-learn MLP of hidden size 640 is trained on top of each model's last layer embeddings. Results are Pearson correlation, reported as MINT's size-weighted mean and pooled standard deviation over their three folds.}
    \label{fig:skempimlp}
\end{figure}

\section{PPI classification benchmarks: details}
\label{app:ppiclassification}
This Appendix elaborates on the PPI classification benchmarks, Section~\ref{sec:ppiclassification}. We use three binary classification benchmarks.

\begin{itemize}[leftmargin=1.2em, topsep=2pt, itemsep=3pt, parsep=0pt, partopsep=0pt]
  \item \textbf{Gold Standard PPI} \citep{bernett2024cracking}: 163{,}019 train / 59{,}260 validation / 52{,}048 test pairs, class-balanced, reported as AUPRC. Built specifically to remove protein overlap, cross-split homology, and degree bias in negative sampling.
  \item \textbf{Human PPI} \citep{xu2022peer}: 26{,}319 train / 234 validation / 180 test pairs, reported as accuracy.
  \item \textbf{Yeast PPI} \citep{xu2022peer}: 4{,}945 train / 95 validation / 394 test pairs, reported as accuracy.
\end{itemize}

We evaluate binary PPI prediction on three datasets using the splits of MINT. Pair-level leakage is absent from all three. Comparing full-sequence hashes, no protein appears in more than one split of any of the three datasets, no pair is duplicated across splits, and no evaluation row contains a protein seen in training. However, Human PPI and Yeast PPI are protein-disjoint re-splits of the PAN \citep{pan2010} and GUO \citep{guo2008} datasets, on which \citet{bernett2024cracking} demonstrated node-degree shortcuts. The re-split removes protein overlap but not the shortcut: with frozen ESM2 650M embeddings, a probe restricted to scoring each protein independently ($\mathrm{logit} = g(a) + g(b)$, which cannot represent any interaction term) reaches 0.82 AUROC on Human PPI and outperforms a pairwise probe on Yeast PPI, 0.72 against 0.66. On the Gold Standard PPI the same probe is at chance, 0.52 against 0.69. We therefore treat Gold Standard PPI as the primary benchmark. We report the other two for comparability with prior work, but do not use them to rank models as they can be largely solved with no interaction knowledge.

We use MINT's probe to evaluate the models: an MLP with a single hidden layer of width 640 is trained on frozen embeddings from each model's last layer selecting on the validation split. Embeddings are mean-pooled over residues and special tokens are excluded. Because the hidden width is fixed while embedding dimension is not, the probe's first layer scales with the model's width: a model producing embeddings of dimension 1280 (e.g. ESM2 650M, MINT) will have a probe much larger than a model producing embeddings of dimension 640 (e.g. PRIMA 150M).

\begin{table}[h]
\centering
\caption{PPI classification results. Gold Standard PPI is AUPRC; Human PPI and Yeast PPI are accuracy. Values are mean $\pm$ standard deviation over three probe-training repetitions; the embeddings, splits and test set are identical across repetitions, so the spread reflects probe initialisation and shuffling alone and not the $\pm0.05$ from the choice of test pairs on Human and Yeast PPI. PRIMA models are post-trained; ESM2 and LC-PLM receive both chains in one input. The best mean in each block is bold.}
\label{tab:ppiclass}
\small
\begin{tabular}{lccc}
\toprule
model & Gold Standard PPI & Human PPI & Yeast PPI \\
\midrule
PRIMA-M 8M   & \textbf{0.671} $\pm$ 0.004 & 0.811 $\pm$ 0.018 & 0.591 $\pm$ 0.019 \\
PRIMA-H 8M   & 0.670 $\pm$ 0.002 & \textbf{0.815} $\pm$ 0.007 & 0.591 $\pm$ 0.009 \\
PRIMA-A 8M   & 0.659 $\pm$ 0.001 & 0.809 $\pm$ 0.014 & \textbf{0.602} $\pm$ 0.005 \\
ESM2 8M      & 0.654 $\pm$ 0.001 & 0.798 $\pm$ 0.009 & 0.585 $\pm$ 0.002 \\
\midrule
PRIMA-M 150M & 0.689 $\pm$ 0.004 & 0.859 $\pm$ 0.007 & 0.619 $\pm$ 0.009 \\
PRIMA-H 150M & 0.687 $\pm$ 0.003 & \textbf{0.891} $\pm$ 0.007 & \textbf{0.646} $\pm$ 0.007 \\
PRIMA-A 150M & 0.675 $\pm$ 0.000 & 0.859 $\pm$ 0.011 & 0.620 $\pm$ 0.009 \\
ESM2 150M    & 0.673 $\pm$ 0.001 & 0.839 $\pm$ 0.016 & 0.605 $\pm$ 0.006 \\
PRIMA-H 650M & \textbf{0.697} $\pm$ 0.001 & 0.887 $\pm$ 0.011 & 0.610 $\pm$ 0.005 \\
ESM2 650M    & 0.667 $\pm$ 0.006 & 0.874 $\pm$ 0.010 & 0.637 $\pm$ 0.013 \\
LC-PLM 740M  & 0.672 $\pm$ 0.002 & 0.889 $\pm$ 0.005 & 0.640 $\pm$ 0.028 \\
MINT 813M    & 0.688 $\pm$ 0.003 & 0.857 $\pm$ 0.009 & 0.630 $\pm$ 0.007 \\
\bottomrule
\end{tabular}
\end{table}

\begin{figure}[h]
    \centering
    \includegraphics[width=0.75\textwidth]{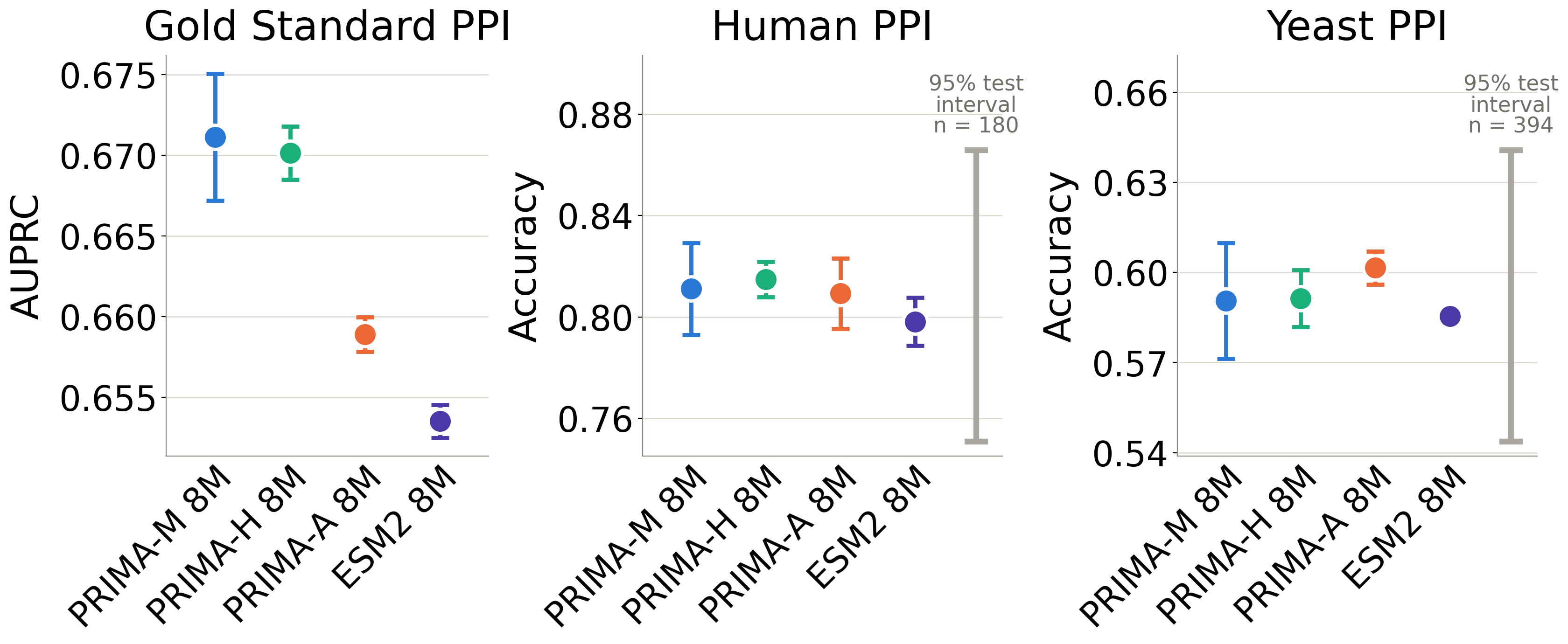}
    \caption{Results of PRIMA-M 8M, PRIMA-H 8M, PRIMA-A 8M and ESM2 8M on Gold Standard PPI, Human PPI and Yeast PPI. Points are the mean and standard deviation over three probe-training repetitions on the same test pairs. Grey bars: the 95\% interval of one model's accuracy from the choice of test pairs, as in Figure~\ref{fig:ppiclassification_150M}. ESM2 receives both chains in one input.}
    \label{fig:ppiclassification_8M}
\end{figure}

All model families produce a $2 \times d_{model}$ readout: each chain is mean-pooled over its own residues, special tokens excluded, and the two vectors are concatenated. PRIMA, ESM2 and LC-PLM read both chains in one input (Appendix~\ref{app:input}). MINT encodes each chain with its ESM2 650M backbone and models inter-chain dependencies through cross-attention blocks, giving $2 \times 1280 = 2560$; we use its \texttt{sep\_chains} readout, which its authors report as its best-performing configuration, and which matches PRIMA's readout construction exactly. Sequences are not cropped for PRIMA, ESM2 or LC-PLM. MINT inputs are cropped at 4098 tokens per chain due to OOM constraints on a 80GB GPU, affecting 1.32\% of Gold Standard PPI rows and no rows of Human PPI or Yeast PPI. In line with MINT, we extract AUPRC for Gold Standard PPI and accuracy for Human and Yeast PPI. We report mean and standard deviation over 3 different initialisation seeds of the MLP probe.

\section{Held-out single-sequence modelling: details}
\label{app:perplexity}

\begin{table}[t]
\centering
\caption{Mean masked-token perplexity by sequence length, on 181{,}883 held-out single chains with no UniRef50 overlap and no length cap. Lower is better; the best in each column within a scale is bold. The last block holds PRIMA-H 650M, ESM2 650M and LC-PLM 740M. The rightmost column is the pooled held-out cross-entropy in nats.}
\label{tab:ppl}
\small
\begin{tabular}{lrrrrrrrr}
\toprule
& $<$200 & 200--500 & 500--1k & 1k--1.5k & 1.5k--2k & 2k--5k & $>$5k & pooled CE \\
sequences & 77{,}783 & 47{,}412 & 25{,}094 & 19{,}939 & 6{,}086 & 5{,}201 & 368 & 181{,}883 \\
\midrule
PRIMA-M 8M   & 11.55 & 10.36 & 10.24 & 10.10 & 9.90 & 9.19 & 6.87 & 2.310 \\
PRIMA-H 8M   & \textbf{11.51} & \textbf{10.29} & \textbf{10.16} & \textbf{9.98} & \textbf{9.73} & \textbf{8.96} & \textbf{6.31} & \textbf{2.301} \\
PRIMA-A 8M   & 11.63 & 10.43 & 10.33 & 10.14 & 9.93 & 9.22 & 6.84 & 2.317 \\
ESM2 8M      & 11.94 & 10.45 & 10.40 & 10.28 & 10.36 & 11.26 & 13.54 & 2.346 \\
\midrule
PRIMA-M 150M & 9.20 & 7.54 & 7.31 & \textbf{7.33} & \textbf{7.25} & \textbf{6.72} & 4.66 & 1.978 \\
PRIMA-H 150M & 9.26 & 7.58 & 7.34 & 7.38 & 7.30 & 6.74 & \textbf{4.63} & 1.985 \\
PRIMA-A 150M & 9.21 & 7.65 & 7.43 & 7.48 & 7.39 & 6.85 & 4.77 & 1.992 \\
ESM2 150M    & \textbf{8.37} & \textbf{6.91} & \textbf{7.04} & 7.63 & 7.99 & 8.15 & 10.28 & \textbf{1.934} \\
\midrule
PRIMA-H 650M & 7.00 & 5.94 & 5.83 & 5.84 & 5.79 & 5.35 & \textbf{3.75} & 1.695 \\
ESM2 650M    & 6.16 & 5.18 & 5.26 & 5.61 & 6.08 & 6.41 & 8.67 & 1.613 \\
LC-PLM 740M  & \textbf{5.72} & \textbf{4.81} & \textbf{4.77} & \textbf{4.79} & \textbf{4.78} & \textbf{4.40} & 6.51 & \textbf{1.474} \\
\bottomrule
\end{tabular}
\end{table}

After pre-training, we evaluate every PRIMA variant on the single sequences from the STRING validation split, excluding all those that appear verbatim in the UniRef50 pre-training corpus. This leaves 181k sequences spanning 23-32{,}000 residues. The task mirrors the training objective: 15\% of tokens are masked and perplexity is computed on the masked positions only, using the same masked positions for every model so that no part of the comparison is mask sampling noise. We report perplexity and stratify the results by length, since ESM2 was trained with a 1024-token cap. The goal of the test is to assess how well the models perform against single sequence PLMs like ESM2, and how well the attention layers can use the position information by state-space layers in the hybrid PRIMA-H, as no PE is directly fed at any point. Note that excluding verbatim matches does not exclude homologs: we sample UniRef90 members from UniRef50 clusters during pre-training, so a held-out chain may still be up to 50\% identical to a training sequence.

Pooled over all 181{,}883 sequences, PRIMA 8M models (loss from 2.301 to 2.317) are ahead compared to ESM2 8M (loss of 2.346); conversely, PRIMA 150M models (loss from 1.978 to 1.992) are behind ESM2 150M (loss of 1.934). At 650M, PRIMA-H (1.695) is behind ESM2 650M (1.613) and LC-PLM 740M (1.474), both trained on $\sim$1T tokens.
This is an indication of what already mentioned in Section~\ref{sec:trainingstrategy}. At 8M the PRIMA models (and likely ESM2 8M as well) are capacity-saturated, and the lower loss of the PRIMA family is an indication of a good combination of architecture and training recipe. The advantage of training ESM2 on $\sim$1T tokens against the $\sim$190B PRIMA used starts showing at 150M, where models are not capacity-saturated. However, the goal of pre-training PRIMA is not to build the best-in-class single sequence model, but rather to have it learn good representations that will transfer to the post-training phase. Moreover, 82.6\% of the evaluation set is 1000 residues or shorter, inside the 1024-token window ESM2 was trained with, so the pooled figure largely reports who is better within that window. Splitting by length gives a different and more informative answer (Figure~\ref{fig:ppl}, Table~\ref{tab:ppl}).

Below 1000 residues ESM2 150M is ahead of every PRIMA variant, by 0.83 perplexity at $<$200 and 0.27 at 500-1000. Between 1000 and 1500 the ordering reverses, and from there the gap widens monotonically: 0.74 at 1500--2000, 1.42 at 2000--5000, and 5.62 above 5000 residues, where ESM2 150M reaches perplexity 10.28 against PRIMA-M's 4.66. The two families move in opposite directions. PRIMA's perplexity falls with length, as expected (longer chains give more context and more internal redundancy) while ESM2's reaches its minimum at 200--500 residues and rises thereafter. The crossover sits at ESM2's training cap. ESM2 degrades past its training length due to RoPE degradation outside the training length distribution, not the mixer, and PRIMA-A is the evidence. Although different from ESM2, PRIMA-A is a pure attention stack with RoPE trained without any length cap, and it tracks the two state-space variants across every bin. FlashAttention in PRIMA-A is what makes training without a cap affordable.

The mixers differ slightly, and attention is last. At 8M the hybrid is best: $-0.0089 \pm 0.0004$ nats against pure state-space and $-0.0160 \pm 0.0004$ against pure attention. At 150M pure state-space is best, by $0.0067 \pm 0.0007$ over the hybrid, with pure attention last at $0.0137 \pm 0.0008$ behind. The ranking changes between scales, but pure attention is last at both. However, these gaps are small, a very small percentage of the overall loss.

The 650M models show the same pattern (Table~\ref{tab:ppl}): ESM2 650M is ahead of PRIMA-H 650M up to 1500 residues and behind from there, consistent with PRIMA-H 650M being held back by its $\sim$5$\times$ smaller pre-training budget rather than by capacity. LC-PLM 740M is ahead of both in every bin up to 5000 residues. LC-PLM's higher mean perplexity above 5,000 residues comes from sequences longer than 10,000 residues, on 30 of 41 of which its predictions are at chance level (perplexity of 33). LC-PLM was pretrained on 1,024-token blocks, and Mamba models trained on contexts that are short relative to their state size do not learn to forget \citep{stuffedmamba}. In line with this, limiting LC-PLM's SSM memory to 1,024 tokens at inference brings its mean perplexity above 10,000 residues from 28.1 to 2.9, with no sequence left at chance, while leaving shorter sequences essentially unchanged.

\section{Efficiency and scaling benchmark: details}
\label{app:costbench}

We measure the cost of a single forward pass, with latency and peak GPU memory, over input lengths from 128 to 65{,}536 tokens on one NVIDIA H100 80GB. We report batch sizes 1 and 8; at batch 8 every cell completes except MINT's from 8{,}192 tokens, which run out of memory, and PRIMA-H 650M's at 65{,}536 tokens (see below). MINT consumes a chain pair, so an input of length $L$ translates as two chains of $L/2$. Every model runs in bf16, the dtype PRIMA is trained in, with the fastest attention kernel available to it (FlashAttention for PRIMA-A and PRIMA-H, PyTorch's block-wise \texttt{scaled\_dot\_product\_attention} for ESM2, and their own implementation for MINT and LC-PLM). A block-wise kernel never materialises the $L \times L$ score matrix, so ESM2's memory grows linearly in length and only its computational cost stays quadratic; measuring attention against a na\"ive implementation would overstate the comparison. Passes are bracketed by \texttt{torch.cuda.synchronize()}, we discard five warm-ups, and we report the median of between 5 and 50 timed passes. One model is tested on the GPU at a time. Passes that exhaust memory are recorded as such.

We observed one issue with the mamba-ssm implementation when processing large inputs. Mamba-ssm's SSD kernel offsets its \texttt{dt} pointer by \texttt{pid\_b}~$\times$~\texttt{stride\_dt\_batch} in 32-bit arithmetic, and \texttt{dt} views the block's input projection, so a forward pass is safe only while $d_{\text{in\_proj}} \cdot B \cdot L < 2^{31}$. This is $1{,}667{,}300$ tokens at 8M ($d_{\text{in\_proj}} = 1288$), $759{,}902$ at 150M ($2826$) and $397{,}976$ at 650M ($5396$), so a batch of 8 at $65{,}536$ tokens is out of reach for PRIMA-H 650M; Table~\ref{tab:cost} marks it \textsc{lim}. At 150M and $L = 32{,}768$ a batch of 23 reproduces a chunked reference exactly and a batch of 24 does not; in bf16 the pass completes, raises nothing, and returns one corrupted row out of 24. The limit is in the implementation, not the architecture: a bare linear layer of the same shape is bit-exact, PRIMA-A has no state-space layers and a wider projection yet computes the same cell correctly. The issue is reported at \url{https://github.com/state-spaces/mamba/issues/686}; the analogous overflow in the Mamba-1 CUDA kernels, \url{https://github.com/state-spaces/mamba/issues/880}, is fixed. A single 64-bit cast in the Triton kernel would lift it. The failure can be silent; no reported number is affected.

\begin{table}[h]
\centering
\small
\caption{Fitted cost scaling, $\text{cost} \propto (\text{tokens})^{k}$, at batch size 8 over $L \geq 16{,}384$, the region where the GPU rather than host-side dispatch is the bottleneck. PRIMA-H 650M is fitted on 16{,}384 and 32{,}768 tokens only (its 65{,}536 cell is \textsc{lim}); MINT on 1{,}024--4{,}096 tokens, since it runs out of memory from 8{,}192. Time recovers the architectures' predicted behaviour; memory is close to linear for every model except MINT, because ESM2 is measured with a block-wise attention kernel that never materialises the score matrix.}
\label{tab:costexp}
\begin{tabular}{llcc}
\toprule
scale & model & time exponent & memory exponent \\
\midrule
\multirow{4}{*}{8M}
 & PRIMA-M   & 0.98 & 0.98 \\
 & PRIMA-H   & 1.40 & 0.98 \\
 & PRIMA-A   & 1.79 & 0.98 \\
 & ESM2 8M  & 1.98 & 0.98 \\
\midrule
\multirow{4}{*}{150M}
 & PRIMA-M     & 1.00 & 0.95 \\
 & PRIMA-H     & 1.32 & 0.95 \\
 & PRIMA-A     & 1.78 & 0.94 \\
 & ESM2 150M  & 1.96 & 0.95 \\
\midrule
\multirow{4}{*}{650M+}
 & PRIMA-H 650M & 1.19 & 0.88 \\
 & ESM2 650M          & 1.91 & 0.91 \\
 & LC-PLM 740M        & 0.98 & 0.91 \\
 & MINT 813M    & 1.74 & 1.63 \\
\bottomrule
\end{tabular}
\end{table}

\begin{table}[t]
\centering
\caption{Inference cost on one H100 80GB, bf16, with each model's fastest available attention kernel. Latency is per sequence; memory is the peak allocated for the whole batch. \textsc{oom} marks a cell that exhausted the 80\,GB device. \textsc{lim} marks a cell not run because it exceeds the 32-bit index limit of the mamba-ssm kernel described above.}
\label{tab:cost}
\small
\setlength{\tabcolsep}{3pt}
\begin{tabular}{lrrrrrrrrrrrr}
\toprule
& \multicolumn{4}{c}{8M scale} & \multicolumn{4}{c}{150M scale} & \multicolumn{4}{c}{650M--813M scale} \\
\cmidrule(lr){2-5}\cmidrule(lr){6-9}\cmidrule(lr){10-13}
$L$ & M & H & A & ESM2 & M & H & A & ESM2 & H & ESM2 & LC-PLM & MINT \\
\midrule
\multicolumn{13}{l}{\emph{latency, ms per sequence --- batch size 1}} \\
512 & 22.0 & 21.5 & 9.1 & 3.5 & 77.0 & 72.8 & 31.4 & 14.8 & 83.3 & 16.4 & 45.0 & 24.1 \\
2{,}048 & 21.8 & 21.3 & 9.1 & 3.8 & 78.3 & 73.6 & 32.3 & 18.8 & 85.0 & 27.8 & 71.0 & 99.7 \\
8{,}192 & 23.4 & 22.9 & 10.0 & 24.2 & 79.7 & 74.0 & 37.0 & 127.6 & 84.7 & 174.8 & 197.3 & 1265.6 \\
16{,}384 & 23.4 & 22.9 & 12.8 & 87.0 & 78.9 & 73.8 & 102.1 & 452.0 & 158.0 & 571.1 & 390.4 & 10546.2 \\
32{,}768 & 23.5 & 23.2 & 39.7 & 334.6 & 114.2 & 144.4 & 329.5 & 1708.6 & 356.0 & 2068.7 & 743.5 & \textsc{oom} \\
65{,}536 & 23.6 & 50.6 & 141.0 & 1316.0 & 221.0 & 366.8 & 1147.9 & 6655.8 & 884.5 & 7839.4 & 1480.6 & \textsc{oom} \\
\addlinespace
\multicolumn{13}{l}{\emph{latency, ms per sequence --- batch size 8}} \\
512 & 2.9 & 2.8 & 1.2 & 0.5 & 9.8 & 9.2 & 4.0 & 2.1 & 10.9 & 3.9 & 11.8 & 9.2 \\
2{,}048 & 2.9 & 2.9 & 1.2 & 1.9 & 9.8 & 9.2 & 5.7 & 11.9 & 17.3 & 19.3 & 44.4 & 93.3 \\
8{,}192 & 3.0 & 3.1 & 4.0 & 22.4 & 27.4 & 26.9 & 32.9 & 120.3 & 72.0 & 164.7 & 128.6 & \textsc{oom} \\
16{,}384 & 4.9 & 6.6 & 11.4 & 85.0 & 53.9 & 58.4 & 96.8 & 441.6 & 154.0 & 562.1 & 257.3 & \textsc{oom} \\
32{,}768 & 9.5 & 16.3 & 38.0 & 330.9 & 107.1 & 137.4 & 320.1 & 1690.9 & 351.3 & 2062.5 & 506.8 & \textsc{oom} \\
65{,}536 & 18.9 & 46.0 & 136.4 & 1313.8 & 214.5 & 362.0 & 1148.7 & 6659.5 & \textsc{lim} & 7913.2 & 1007.7 & \textsc{oom} \\
\addlinespace
\multicolumn{13}{l}{\emph{peak memory, GB --- batch size 1}} \\
512 & 0.06 & 0.06 & 0.05 & 0.06 & 0.36 & 0.36 & 0.35 & 0.35 & 1.35 & 1.37 & 1.57 & 1.76 \\
2{,}048 & 0.07 & 0.07 & 0.07 & 0.08 & 0.40 & 0.40 & 0.39 & 0.40 & 1.44 & 1.48 & 1.67 & 2.89 \\
8{,}192 & 0.15 & 0.15 & 0.13 & 0.16 & 0.57 & 0.57 & 0.53 & 0.60 & 1.77 & 1.89 & 2.05 & 20.82 \\
16{,}384 & 0.24 & 0.25 & 0.21 & 0.27 & 0.80 & 0.80 & 0.72 & 0.88 & 2.22 & 2.45 & 2.55 & 77.97 \\
32{,}768 & 0.44 & 0.44 & 0.37 & 0.49 & 1.26 & 1.26 & 1.10 & 1.42 & 3.13 & 3.57 & 3.57 & \textsc{oom} \\
65{,}536 & 0.83 & 0.83 & 0.69 & 0.94 & 2.18 & 2.18 & 1.87 & 2.51 & 4.93 & 5.80 & 5.60 & \textsc{oom} \\
\addlinespace
\multicolumn{13}{l}{\emph{peak memory, GB --- batch size 8}} \\
512 & 0.10 & 0.10 & 0.09 & 0.10 & 0.46 & 0.46 & 0.43 & 0.44 & 1.56 & 1.55 & 1.80 & 2.42 \\
2{,}048 & 0.25 & 0.25 & 0.21 & 0.26 & 0.81 & 0.81 & 0.72 & 0.77 & 2.24 & 2.21 & 2.56 & 11.38 \\
8{,}192 & 0.83 & 0.83 & 0.69 & 0.90 & 2.19 & 2.19 & 1.87 & 2.07 & 4.94 & 4.83 & 5.60 & \textsc{oom} \\
16{,}384 & 1.61 & 1.61 & 1.33 & 1.74 & 4.02 & 4.02 & 3.40 & 3.81 & 8.55 & 8.33 & 9.66 & \textsc{oom} \\
32{,}768 & 3.17 & 3.17 & 2.61 & 3.43 & 7.70 & 7.70 & 6.45 & 7.30 & 15.76 & 15.32 & 17.79 & \textsc{oom} \\
65{,}536 & 6.28 & 6.29 & 5.17 & 6.82 & 15.05 & 15.05 & 12.57 & 14.26 & \textsc{lim} & 29.30 & 34.03 & \textsc{oom} \\
\bottomrule
\end{tabular}
\end{table}


\end{document}

%% file: math_commands.tex
\usepackage{amsmath,amsfonts,bm}

\def\eqref#1{equation~\ref{#1}}

\def\1{\bm{1}}

\DeclareMathAlphabet{\mathsfit}{\encodingdefault}{\sfdefault}{m}{sl}
\SetMathAlphabet{\mathsfit}{bold}{\encodingdefault}{\sfdefault}{bx}{n}

